%% file: main.tex
\PassOptionsToPackage{table,dvipsnames}{xcolor}
\documentclass[twocolumn]{galbot}

\usepackage{amsmath,amssymb}
\usepackage{xspace}
\usepackage{etoolbox}
\usepackage{environ}

\input{preamble}

\makeatletter
\DeclareRobustCommand\onedot{\futurelet\@let@token\@onedot}
\def\@onedot{\ifx\@let@token.\else.\null\fi\xspace}
\def\eg{\emph{e.g}\onedot} 
\def\ie{\emph{i.e}\onedot} 
 
 \def\vs{\emph{vs}\onedot}
 
\makeatother

\crefname{figure}{Fig.}{Figs.}  \Crefname{figure}{Figure}{Figures}
\crefname{table}{Tab.}{Tabs.}   \Crefname{table}{Table}{Tables}
\crefname{section}{Sec.}{Secs.} \Crefname{section}{Section}{Sections}
\crefname{appendix}{Sec.}{Secs.} \Crefname{appendix}{Section}{Sections}
\crefname{equation}{Eq.}{Eqs.}  \Crefname{equation}{Equation}{Equations}

\usepackage{adjustbox}
\makeatletter
\newsavebox\ura@tabbox
\let\ura@tabular\tabular \let\ura@endtabular\endtabular
\expandafter\let\expandafter\ura@tabularstar\csname tabular*\endcsname
\expandafter\let\expandafter\ura@endtabularstar\csname endtabular*\endcsname
\newcommand\ura@fittables{%
  \RenewEnviron{tabular}[2][c]{%
    \sbox\ura@tabbox{\ura@tabular[##1]{##2}\BODY\ura@endtabular}%
    \ifdim\wd\ura@tabbox>\linewidth\resizebox{\linewidth}{!}{\usebox\ura@tabbox}\else\usebox\ura@tabbox\fi}%
  \RenewEnviron{tabular*}[2]{%
    \sbox\ura@tabbox{\ura@tabular{##2}\BODY\ura@endtabular}%
    \ifdim\wd\ura@tabbox>##1\relax\resizebox{##1}{!}{\usebox\ura@tabbox}%
    \else\ura@tabularstar{##1}{##2}\BODY\ura@endtabularstar\fi}%
}
\AtBeginEnvironment{table}{\ura@fittables}
\AtBeginEnvironment{table*}{\ura@fittables}
\makeatother

\makeatletter
\let\ura@setcounter\setcounter
\newcommand{\ura@skippage}{\renewcommand{\setcounter}[2]{\ifstrequal{##1}{page}{}{\ura@setcounter{##1}{##2}}}}
\newcommand{\maketitlesupplementary}{\let\setcounter\ura@setcounter
  \twocolumn[{\noindent{\huge\sffamily\bfseries Appendix\par}\vskip 1em}]}%
\makeatother

\title{URA: Universal Real-World Adaptation for Humanoid Motion Tracking in Minutes}

\author[1,2,*]{Haozhe Jia}
\author[1,3,*]{Yufan Zhou}
\author[1,4,5,*]{Chunlin Peng}
\author[1,2,*]{Youcheng Fan}
\author[2]{Yuan Zhang}
\author[1]{Boyu Yue}
\author[1]{Haofei Lu}
\author[1]{Chenghuai Lin}
\author[1]{Yuxuan Ma}
\author[1]{Xudong Xu}
\author[1]{Jilong Wang}
\author[1,7,\dagger]{Li Yi}
\author[1,6,8,\dagger]{He Wang}
\affiliation[1]{\mbox{Galbot}}
\affiliation[2]{\mbox{Shandong University}}
\affiliation[3]{\mbox{The University of Hong Kong}}
\affiliation[4]{\mbox{Zhongguancun Academy}}
\affiliation[5]{\mbox{Shanghai Jiao Tong University}}
\affiliation[6]{\mbox{Peking University}}
\affiliation[7]{\mbox{Tsinghua University}}
\affiliation[8]{\mbox{Beijing Key Laboratory of Embodied Intelligence Foundation Models}}
\contribution[*]{Equal contribution}
\contribution[\dagger]{Corresponding authors}

\date{\today}
\page{\url{https://ura-humanoid.github.io/}}

\let\abstract\relax
\NewEnviron{abstract}{\global\let\URAabstract\BODY}
\input{sec/0_abstract}
\makeatletter\def\abstractlist{{\color{galbotfg}\URAabstract}}\makeatother

\titlespacing*{\section}{0pt}{3.0ex plus 1ex minus 1ex}{2.0ex plus .2ex minus .5ex}
\begin{document}
\maketitle
\pagestyle{plain}

\input{sec/arxiv_teaser}
\input{sec/1_intro}
\input{sec/2_related_work}
\input{sec/3_method}

\input{sec/4_experiments}

\input{sec/5_conclusion}

\section*{Acknowledgments}
This work was partially supported by New Generation Artificial Intelligence-National Science and Technology Major Project (No. 2025ZD0122905).

{
    \small
    \setlength{\bibsep}{2pt plus 1pt}%
    \bibliographystyle{ieeenat_fullname}
    \bibliography{main}
}

\titlespacing*{\section}{0pt}{3.0ex plus 1ex minus .2ex}{2.0ex plus .2ex}
\flushbottom
\makeatletter\ura@skippage\makeatother
\input{sec/7_supplementary}

\end{document}

%% file: preamble.tex
\usepackage{multirow}
\usepackage{tikz}
\usetikzlibrary{arrows.meta,positioning}

\definecolor{pOurs}{HTML}{0071E3}
\definecolor{pBase}{HTML}{F27D5A}
\definecolor{pBlue}{HTML}{648EF6}
\definecolor{pAmber}{HTML}{FEB600}
\definecolor{pLav}{HTML}{9899E3}
\definecolor{pInk}{HTML}{262626}
\definecolor{pInkLight}{HTML}{7F7F7F}
\definecolor{pRule}{HTML}{CCCCCC}
\definecolor{pPaper}{HTML}{FAFAFA}
\definecolor{pCtx}{HTML}{8C8C8C}
\colorlet{pWM}{pAmber}
\colorlet{pAct}{pOurs}

\usepackage{microtype}

\renewcommand{\paragraph}[1]{\par\vspace{.3em}\noindent\textbf{#1}\hspace{0.45em}}

\AtBeginDocument{%
  \setlength{\abovedisplayskip}{4.5pt plus 1.5pt minus 1.5pt}%
  \setlength{\belowdisplayskip}{4.5pt plus 1.5pt minus 1.5pt}%
  \setlength{\abovedisplayshortskip}{2pt plus 1pt}%
  \setlength{\belowdisplayshortskip}{2pt plus 1pt}%
}

%% file: sec/0_abstract.tex
\begin{abstract}
Humanoid motion trackers trained in simulation can lose accuracy on real hardware due to dynamics mismatches. We present \textbf{URA} (\textbf{U}niversal \textbf{R}eal-World \textbf{A}daptation), which improves existing trackers from minutes of real experience without repeated simulator tuning. Our key idea is to retain dynamics knowledge acquired across humanoid embodiments as a reusable adaptation prior. URA builds on a privilege-free \textbf{World--Action--Value (WAV)} transformer pretrained across 61 humanoids to infer dynamics from proprioceptive history and robot physical descriptors. Limited real rollouts calibrate its world model, and differentiable imagined rollouts improve both its own actor and independently trained trackers, including GEAR-SONIC and ScaleBFM. On a healthy and an aged Unitree~G1, 5--10 minutes of rollouts reduce global tracking error on held-out motions by 5--21\% across all 12 settings. Even calibration on a single walk improves other motions, demonstrating that physical experience can benefit a broader motion repertoire. A challenging dance specialist also benefits: four minutes of rollouts reduce global tracking error by 69\%, addressing a remaining deployment gap without returning to a physics simulator. In simulation, URA recovers failing aerial skills, adapts to unseen humanoids, and outperforms a single-robot world model. Together, these results demonstrate data-efficient real-world improvement of both generalist and specialist humanoid trackers.
\end{abstract}

%% file: sec/arxiv_teaser.tex
\begin{figure*}[t]
\centering
\includegraphics[width=\textwidth]{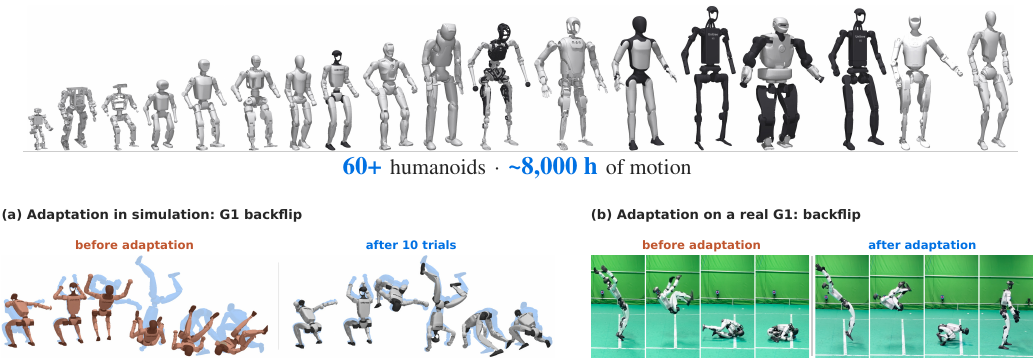}
\caption{\textbf{Pretrained across embodiments, \textsc{URA} adapts humanoid motion trackers to real hardware in minutes.} Top: one privilege-free World--Action--Value (\textsc{WAV}) model is pretrained across 61 humanoids (a selection at true scale, three of them unseen in pretraining). (a)~In simulation, a G1 backflip that fails zero-shot is landed after 10 adaptation trials (under one minute of motion). (b)~On a physical G1, adaptation turns a backflip that ends on the robot's back into one that lands and stands up (frames at the same reference times).}
\label{fig:teaser}
\end{figure*}

%% file: sec/1_intro.tex
\section{Introduction}
\label{sec:intro}

Motion tracking has become a fundamental approach to humanoid whole-body control~\cite{araujo2026gmr,luo2023phc,peng2018deepmimic}. A single tracker can follow large motion libraries~\cite{chen2025gmt,luo2026sonic,qi2026humanoidgpt,zeng2026scalebfm}, perform agile skills~\cite{liao2026beyondmimic,xie2025kungfubot,zhang2026latent}, and support whole-body teleoperation~\cite{cheng2024exbody,fu2024humanplus,he2024omnih2o,he2024h2o,ze2025twist}. Yet these capabilities are mostly learned in simulation and deployed with frozen weights. Real robots depart from their simulators through modeling errors, assembly offsets, payloads, and wear~\cite{hwangbo2019learning,tan2018simtoreal}. Precisely identifying and reproducing every discrepancy is difficult, and the resulting mismatch can degrade tracking or cause demanding motions to fail. The challenge is to improve an existing tracker on its own hardware using limited physical interaction, while preserving its broader motion repertoire.

Domain randomization~\cite{peng2018dynamics,tobin2017domain} and history-based identification~\cite{kumar2021rma,lee2020learning,yu2017uposi} improve robustness to dynamics variation, while real-world adaptation adjusts control using target-robot experience~\cite{chen2026humanoidndm,he2025asap,xie2026fada}. Learned world models offer a data-efficient route by reusing this experience for policy optimization through imagined rollouts~\cite{hafner2020dreamer,janner2019mbpo,liao2026supermimic,xu2022shac}. However, the model must be usable without inaccessible simulator inputs and amenable to calibration from little data. Privileged inputs in existing dynamics and value models complicate deployment~\cite{liao2026supermimic,luo2026sonic,zeng2026scalebfm}, while simulation-pretrained models for real-world adaptation have primarily been developed for individual robots~\cite{huang2026lift,levy2026simdist}. This raises a question: can cross-embodiment pretraining provide a reusable dynamics prior for improving independently trained trackers, with gains extending beyond the calibration motions?

We introduce \textbf{URA} (\textbf{U}niversal \textbf{R}eal-World \textbf{A}daptation), built on a privilege-free \textbf{World--Action--Value (\textsc{WAV})} transformer pretrained across 61 humanoids and approximately 8{,}000 robot-hours of retargeted motion. Our key idea is to retain the dynamics knowledge acquired across embodiments as an adaptation prior, rather than deploying only the actor. Exposure to diverse physical responses, coupled with history-based dynamics identification, is intended to provide a transferable initialization for target-robot calibration. \textsc{WAV} conditions on proprioceptive history, reference motions, and a dimensionless physical descriptor computed from the robot specification. The world model and policy occupy separate roles with role-specific weights within one token sequence, while the value head reads their shared dynamics-aware history encoding. Pretraining also yields a single actor that controls all 61 training embodiments and transfers zero-shot to unseen generated bodies.

After deployment, \textsc{URA} calibrates the world model on target-robot rollouts and updates the policy and value function through differentiable imagined rollouts (\cref{fig:overview}). A canonical joint-target interface enables the same pretrained prior to support \textsc{URA}'s actor and independently trained differentiable trackers, including GEAR-SONIC (SONIC)~\cite{luo2026sonic} and ScaleBFM~\cite{zeng2026scalebfm}. Hardware adaptation uses logged real transitions without returning to a physics simulator.

Our real-world experiments show that adaptation on a few motions benefits motions beyond those used to collect data. On a healthy and an aged Unitree~G1, 5--10\,minutes of rollouts reduce the held-out global tracking error of GEAR-SONIC and ScaleBFM by 5--21\%. Even a single continuous walk provides useful calibration for improving other motions. Thus, improving a generalist tracker need not require collecting real-world experience for every skill in its repertoire. An embodiment-held-out simulation study further demonstrates this transfer on unfamiliar robots: adapting on one motion improves tracking of other motions on humanoids excluded from pretraining.

\textsc{URA} also offers a direct route to improving difficult motion specialists without repeated simulator adjustment and redeployment. On an aged G1, a specialist trained in simulation for a challenging dance still exhibits substantial real-world tracking error. Using only four minutes of rollouts from that dance, \textsc{URA} reduces its global tracking error by 69\%, without modifying the physics simulator or returning to simulation-based policy training. Simulation experiments likewise recover aerial skills that fail before adaptation. Together, these findings position large-scale simulation pretraining not as the endpoint of controller development, but as a foundation for efficiently improving both generalist and specialist trackers on their target hardware.

%% file: sec/2_related_work.tex
\section{Related Work}
\label{sec:related_work}

\paragraph{Humanoid motion tracking.}
Humanoid motion tracking has progressed from single-motion imitation~\cite{peng2018deepmimic,peng2020imitating} and simulated character control~\cite{won2020scalable,luo2023phc,luo2024pulse,tessler2024maskedmimic} to real-robot whole-body control, where motion retargeting~\cite{araujo2026gmr} and teleoperation~\cite{he2024h2o,he2024omnih2o,ze2025twist,liu2026heft} provide references for expressive~\cite{cheng2024exbody,fu2024humanplus,ji2026exbody2} and agile skills~\cite{he2025asap,xie2025kungfubot,liao2026beyondmimic,zhang2026latent}. Predominantly trained with model-free PPO~\cite{schulman2017ppo,rudin2021minutes,makoviychuk2021isaacgym}, recent generalist trackers scale to large motion libraries (GMT~\cite{chen2025gmt}, GEAR-SONIC~\cite{luo2026sonic}, ScaleBFM~\cite{zeng2026scalebfm}, MimicLite~\cite{robotparty2026mimiclite}, Humanoid-GPT~\cite{qi2026humanoidgpt}) or curate them for data efficiency (LIMMT~\cite{guan2026limmt}), while SuperMimic~\cite{liao2026supermimic} improves efficiency by back-propagating policy gradients through a differentiable world model with critic bootstrapping. Recent work has also explored cross-embodiment control~\cite{wang2018nervenet,huang2020smp,kurin2021amorpheus,gupta2022metamorph,trabucco2022anymorph,reed2022gato,doshi2024crossformer,sferrazza2024bot,patel2025getzero}, from locomotion~\cite{shafiee2024manyquadrupeds,bohlinger2024urma,ai2025embodimentscaling,xue2026xhugwbc,lin2026hzero} to whole-body tracking~\cite{peng2026eagle,zhang2026xwbc,li2026mimicall,yang2026morphmimic} and fine-tuning to new bodies (Any2Any~\cite{yang2026any2any}). Yet these trackers remain fixed after deployment, relying on domain randomization~\cite{peng2018dynamics} or history and meta-adaptation~\cite{kumar2021rma,radosavovic2024humanoid,liu2025locoformer,nagabandi2019adapt}, and existing model-based trackers condition their simulation dynamics models on privileged parameters without adapting them on hardware. In contrast, \textsc{URA} jointly models World, Action, and Value (\textsc{WAV}) in a privilege-free transformer across 61 humanoids, enabling zero-shot cross-embodiment control while retaining its world--value model for real-world adaptation.

\paragraph{Real-world adaptation.}
Learning from physical interaction has been explored via model-free RL~\cite{haarnoja2019walk,smith2022legged,smith2023walk} and world models~\cite{deisenroth2011pilco,yang2019dataefficient,wu2022daydreamer,hafner2025dreamerv3,hansen2024tdmpc2,li2025rwm}, including world--action models~\cite{lyu2025dywa,lyu2026lda,feng2026wamttt}. To adapt simulation-trained humanoid controllers, ASAP~\cite{he2025asap} learns a residual action model from real rollouts to fine-tune the policy in simulation, and FADA~\cite{xie2026fada} updates the inverse-dynamics module of a distilled planner--inverse-dynamics policy on a small amount of real data. HumanoidNDM~\cite{chen2026humanoidndm} fits a proprioceptive dynamics network on real G1 trajectories and optimizes policies via differentiable rollouts with structured reference perturbations. However, it fits a value-free model for individual motion--disturbance settings without transferring a pretrained or calibrated model to held-out motions or external generalist trackers. Other works transfer simulation-pretrained world models to hardware: SimDist~\cite{levy2026simdist} adapts latent dynamics for online planning, and LIFT~\cite{huang2026lift} fine-tunes a physics-informed world model with a locomotion policy, whereas cross-embodiment world models~\cite{danesh2026qwm,yang2026morphmimic} are used only for simulation policy training. \textsc{URA} bridges these directions by retaining a 61-humanoid world--value model, calibrating it on a few real reference motions, and improving held-out motions through imagined rollouts while adapting external generalist trackers (GEAR-SONIC, ScaleBFM).

%% file: sec/3_method.tex
\section{Method}
\label{sec:method}

\input{sec/method/fig_overview}

To adapt a humanoid tracker on real hardware from minutes of interaction, the robot must retain a differentiable world and value model that requires no privileged simulator inputs and generalizes across wide shifts in physical dynamics (\cref{fig:overview}). We define a canonical joint interface and dimensionless physical descriptor (\cref{sec:method:setting}), introduce the privilege-free World--Action--Value (\textsc{WAV}) transformer with history-based dynamics inference (\cref{sec:method:wam}), pretrain it across 61 humanoids (\cref{sec:method:learning}), and use the retained engine for real-world adaptation (\cref{sec:method:practice}).
\input{sec/method/0_setting}
\input{sec/method/1_wam}
\input{sec/method/2_learning}
\input{sec/method/3_practice}

%% file: sec/method/fig_overview.tex
\begin{figure*}[t]
\centering
\begin{adjustbox}{max width=\textwidth}
\begin{tikzpicture}[
  font=\rmfamily\scriptsize, text=pInk,
  head/.style={font=\rmfamily\footnotesize\bfseries, anchor=west},
  tok/.style={draw=#1!100!black, fill=#1!22, line width=0.5pt, rounded corners=1.2pt, minimum width=0.38cm, minimum height=0.38cm, inner sep=0pt},
  sm/.style={font=\rmfamily\scriptsize\itshape, text=pInkLight, text height=1.6ex, text depth=0.4ex, inner sep=1pt},
  arr/.style={-{Stealth[length=3.0pt,width=2.6pt]}, line width=0.6pt},
  box/.style={rounded corners=3pt, line width=0.6pt},
  out/.style={box, draw=#1!85!black, fill=#1!15, text=#1!60!black, minimum height=0.42cm, inner xsep=5pt, text height=1.6ex, text depth=0.5ex},
]
\node[head] at (-0.15,4.15) {(a) World--action--value model (WAV)};

\draw[box, draw=pRule, fill=pPaper] (-0.15,1.40) rectangle (9.05,3.02);
\node[font=\rmfamily\scriptsize\bfseries, text height=1.6ex, text depth=0.4ex] at (4.45,2.79) {One transformer};
\foreach \y/\c/\n in {2.42/pCtx/context role, 2.02/pWM/world-model role, 1.62/pAct/action role} {
  \fill[\c!18, rounded corners=1.5pt] (0.0,\y-0.15) rectangle (8.90,\y+0.15);
  \node[sm, text=\c!65!black] at (4.45,\y) {\n};
}

\def\ty{0.72}
\node[tok=pCtx] (k0) at (0.20,\ty) {};  \node[tok=pCtx] (k1) at (0.62,\ty) {};
\node[tok=pCtx] (f0) at (1.30,\ty) {};  \node[tok=pCtx] (f1) at (1.72,\ty) {}; \node[tok=pCtx] (f2) at (2.14,\ty) {};
\node[tok=pCtx] (n0) at (2.80,\ty) {};  \node[tok=pCtx] (n1) at (3.22,\ty) {}; \node[tok=pCtx] (n2) at (3.64,\ty) {};
\node[tok=pWM]  (e0) at (4.35,\ty) {};
\node[tok=pAct] (r0) at (5.05,\ty) {};  \node[tok=pAct] (r1) at (5.47,\ty) {};
\node[tok=pAct, line width=1.0pt] (qa) at (6.45,\ty) {};
\node[tok=pWM,  line width=1.0pt] (qd) at (8.15,\ty) {};
\foreach \n in {k0,k1,f0,f1,f2,n0,n1,n2,e0,r0,r1,qa,qd} \draw[arr, draw=pRule] (\n.north) -- ++(0,0.42);
\foreach \x/\t in {0.41/M, 1.72/H_{\text{old}}, 3.22/H_{\text{recent}}, 4.35/S, 5.26/R, 6.45/Q_a, 8.15/Q_s}
  \node[text height=1.6ex, text depth=0.5ex] at (\x,0.30) {$\t$};
\foreach \x/\a in {0.50/morphology, 1.72/older\\history, 3.22/recent\\history, 4.35/base\\state\\(est.), 5.26/reference, 6.45/action\\query, 8.15/state\\query}
  \node[sm, anchor=north, align=center, text height=, text depth=, inner sep=0.5pt] at (\x,0.06) {\strut\a};

\foreach \x/\c/\t in {1.07/pCtx/value $V$, 6.45/pAct/action $a_t$, 8.15/pWM/next state $\hat s_{t+1}$} {
  \node[out=\c] (o) at (\x,3.66) {\t};
  \draw[arr, draw=\c!80!black, shorten <=0.6pt, shorten >=1.4pt] (\x,3.02) -- (o.south);
}

\begin{scope}[shift={(9.98,0.50)}]
  \def\cs{0.385}
  \foreach \r/\row in {0/{1,0,0,0,0,0,0},1/{1,1,1,0,0,0,0},2/{1,0,1,0,0,0,0},3/{1,1,1,1,0,0,0},4/{0,0,1,0,1,0,0},5/{0,0,1,0,1,1,0},6/{1,1,1,1,0,0,1}} {
    \foreach \v [count=\c from 0] in \row {
      \pgfmathsetmacro{\x}{\cs*\c}\pgfmathsetmacro{\y}{2.05-\cs*\r}
      \ifnum\v=1 \fill[pInk!70, rounded corners=0.5pt] (\x+0.03,\y+0.03) rectangle (\x+\cs-0.03,\y+\cs-0.03);
      \else \draw[pRule, line width=0.3pt, rounded corners=0.5pt] (\x+0.03,\y+0.03) rectangle (\x+\cs-0.03,\y+\cs-0.03); \fi
    }
  }
  \foreach \c/\n in {0/M,1/H_{\text{old}},2/H_{\text{recent}},3/S,4/R,5/Q_a,6/Q_s} {
    \node[font=\fontsize{6}{7}\selectfont, anchor=west, rotate=90, inner sep=0pt] at ({\cs*(\c+0.5)},{2.05+\cs+0.06}) {$\n$};
    \node[font=\fontsize{6}{7}\selectfont, anchor=east, inner sep=1pt] at (0.0,{2.05-\cs*(\c-0.5)}) {$\n$};
  }
  \node[font=\rmfamily\scriptsize\bfseries, anchor=north] at (\cs*3.5,{2.05-6*\cs-0.06}) {Attention mask};
\end{scope}

\begin{scope}[shift={(15.05,0)}]
  \node[head] at (-2.25,4.15) {(b) Adaptation after deployment};
  \node[box, draw=pInk!55, fill=white, align=center, minimum width=2.05cm, minimum height=0.66cm] (try) at (0,2.95) {try the motion};
  \node[box, draw=pWM!85!black, fill=pWM!15, align=center, minimum width=2.05cm, minimum height=0.66cm] (wm) at (1.18,1.05) {refit world \& value};
  \node[box, draw=pAct!85!black, fill=pAct!15, align=center, minimum width=2.05cm, minimum height=0.66cm] (pi) at (-1.18,1.05) {improve policy};
  \draw[arr, line width=0.8pt, draw=pInk!65, shorten <=1.2pt, shorten >=1.6pt] (try.east) to[bend left=40] (wm.north);
  \draw[arr, line width=0.8pt, draw=pInk!65, shorten <=1.2pt, shorten >=1.6pt] (wm.south) to[bend left=38] (pi.south);
  \draw[arr, line width=0.8pt, draw=pInk!65, shorten <=1.2pt, shorten >=1.6pt] (pi.north) to[bend left=40] (try.west);
  \node[sm, align=center, text height=, text depth=] at (0,1.95) {minutes of\\target data};
\end{scope}
\end{tikzpicture}
\end{adjustbox}
\vspace{-4pt}
\caption{\textbf{Overview of \textsc{URA}.} (a) The world model and policy are roles of one sequence transformer (\textsc{WAV}), and the value head reads its history encoding. \textsc{WAV} is conditioned on the dimensionless physical descriptor $\kappa_r$, recent proprioceptive history, and the reference motion. (b) Retained after deployment, the pretrained world--value model calibrates to real hardware or unseen bodies in minutes and improves either \textsc{URA}'s own actor or any off-the-shelf generalist tracker through 32-step imagined rollouts.}
\label{fig:overview}
\end{figure*}
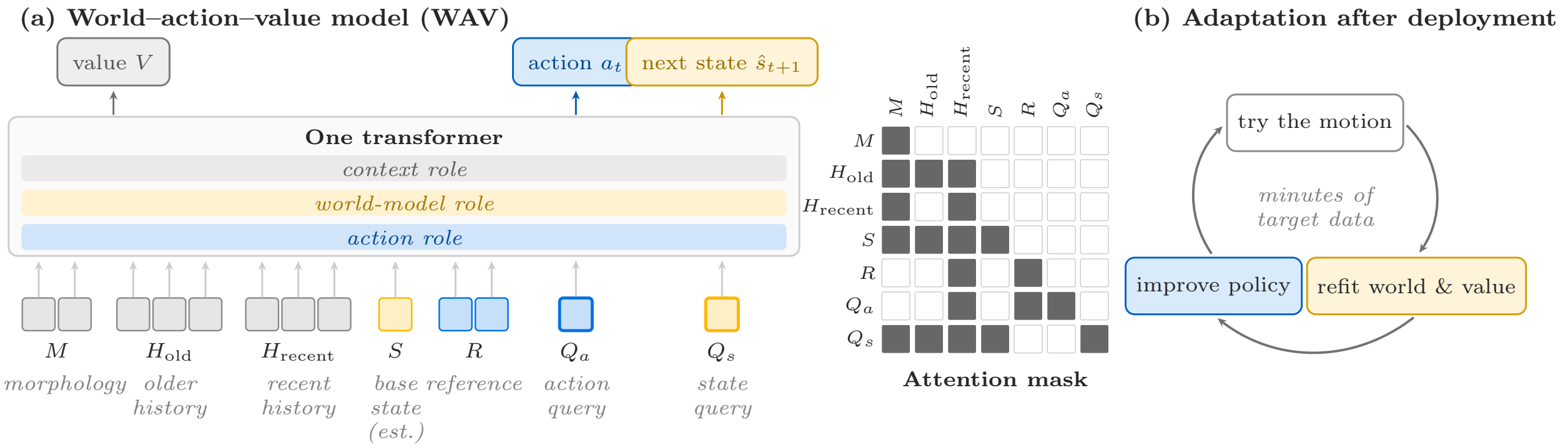

%% file: sec/method/0_setting.tex
\subsection{Unified Embodiment Interface and Physical Descriptor}
\label{sec:method:setting}

To scale world-model pretraining across humanoid robots with diverse physical characteristics, and to allow the pretrained world--value engine to plug directly into off-the-shelf motion trackers after deployment, we map the actuated joints of any robot $r$ onto 31 canonical joint slots covering the hips, knees, ankles, waist, shoulders, elbows, and wrists. Joints absent on a given robot leave their corresponding slots empty. At time $t$, the controller receives proprioception $o_t$ (joint positions and velocities per slot, root angular velocity, and projected gravity), the previous action $a_{t-1}$, and a future reference window $g_t$ (target body poses and joint positions in the robot's heading frame, normalized by robot size). The policy outputs one PD joint target per slot ($a_t$), with empty slots masked to zero, sharing the same state--action interface across all bodies and external policies.

\paragraph{Physical descriptor and hierarchical morphology encoding.}
While the canonical slot layout specifies kinematic correspondence, dynamics prediction and control require knowing the robot's nominal physical properties. Computed once from the robot specification, the descriptor $\kappa_r=(\{\kappa_{r,j}\}_{j=1}^{31},\,\kappa_{r,\mathrm{glob}})\in\mathbb{R}^{722}$ provides 23 features per slot $\kappa_{r,j}$ (existence flag $m_j\in\{0,1\}$, kinematic chain and depth, joint axis and position, angle limits, default pose, PD gains, torque and velocity limits, armature, and subtree mass) and nine global features $\kappa_{r,\mathrm{glob}}$ for height $h$, mass $m$, and limb proportions (\cref{app:impl}). All quantities are made dimensionless using $h$, $m$, and gravity $g$~\cite{alexander1983dynamic} (lengths scaled by $h$, torques by $mgh$, time constants by $\sqrt{h/g}$, with gains and limits on a log scale). A morphology encoder maps $\kappa_r$ into (1)~per-slot physical embeddings $e_j = m_j\,\mathrm{RMSNorm}(\mathrm{MLP}_{\mathrm{slot}}(\kappa_{r,j}))\in\mathbb{R}^D$ and (2)~four global morphology tokens $\mathbb{R}^{4\times D}$ projected from the masked mean of $\{e_j\}$ and $\kappa_{r,\mathrm{glob}}$, grounding the model in nominal physical parameters while leaving unmodeled hardware shifts and wear to be inferred online from history.

%% file: sec/method/1_wam.tex
\subsection{Privilege-Free World--Action--Value (\textsc{WAV}) Architecture}
\label{sec:method:wam}

Existing model-based trackers and asymmetric actor--critic methods~\cite{pinto2018asymmetric} feed privileged simulator states (such as ground-truth friction, payloads, and motor gains) into separate world or value networks, which must be discarded on physical hardware. \textsc{URA} instead (1)~\textbf{unifies World, Value, and Action (\textsc{WAV}) in one shared token sequence}~\cite{chen2021decision,janner2021trajectory} so all three build on one dynamics-aware history encoding, and (2)~\textbf{eliminates all privileged inputs while using a 50-step proprioceptive history to implicitly identify hardware dynamics} in the spirit of RMA~\cite{kumar2021rma}. Each control step processes five token groups (\cref{fig:overview}a):
(i)~\textbf{Morphology $M$}, four global morphology tokens mapped from $\kappa_r$;
(ii)~\textbf{Long-horizon history $H$}, embedding past steps as $\mathrm{Lin}([o_i,a_{i-1}])$ with rotary temporal positions~\cite{su2024roformer} over a 50-step horizon (the ten most recent steps form $H_{\text{recent}}$, and earlier steps subsampled every fifth frame form $H_{\text{old}}$ to capture longer-term dynamics signatures);
(iii)~\textbf{Base state $S$}, the noisy estimated root height and heading-frame linear velocity (scaled by robot size), which enter the world model only;
(iv)~\textbf{Reference $R$}, concatenating the embedded reference window $g_t$ with four policy-side morphology tokens (alongside $\{e_j\}$) so the deployed actor runs without the world-model branch; and
(v)~\textbf{Queries}, where the action query $Q_a$ decodes $a_t$ and the state query $Q_s=\mathrm{Lin}(a_t)$ predicts the resulting state transition in a second pass.

\paragraph{One sequence, role-specific weights.}
Following the mixture-of-transformers design~\cite{liang2025mot}, each layer maintains role-specific RMSNorms~\cite{zhang2019rmsnorm}, attention projections, and SwiGLU~\cite{shazeer2020glu} feed-forward weights for three roles (context $(M,H)$, world model $(S,Q_s)$, and action $(R,Q_a)$) coupled through one masked attention pass (\cref{fig:overview}a). All history steps share the context weights: $Q_s$ attends to $(M,H,S)$ over the full 50-step horizon to infer active dynamics and pass gradients to the actor, while the action path $(R,Q_a)$ attends only to the recent 10-step window $H_{\text{recent}}$ and $R$ so the deployed actor runs without world-model tokens. No token attends to the queries, preventing leakage into the policy.

\paragraph{Slot-conditioned readout and privilege-free execution.}
To translate the shared sequence into embodiment-specific actions and state transitions without privileged inputs, each role uses a dedicated readout head. Given the final action-query representation $h_a\in\mathbb{R}^D$ from $Q_a$, a slot-conditioned head decodes each joint target $a_{t,j}$ by modulating a canonical per-slot readout $(w_j,b_j)$ with that slot's physical embedding $e_j$~\cite{ha2017hypernetworks}:
\begin{equation}
a_{t,j} = m_j\Big(\big\langle h_a,\, w_j + \tfrac{1}{D}W e_j\big\rangle + b_j + \tfrac{1}{D}\langle c,\, e_j\rangle\Big),
\label{eq:slot_head}
\end{equation}
where $W\in\mathbb{R}^{D\times D}$ and $c\in\mathbb{R}^{D}$ are shared learned parameters, adapting each joint's gain and bias to its axis, effort limit, and stiffness $K_p$. A dynamics head reads $Q_s$ to predict the state delta, and the value head, a small MLP, reads the context role's output pooled over $H_{\text{old}}$ (trained by the world-model loss) with the state, $g_t$, and $\kappa_r$. While $\kappa_r$ supplies the nominal specification, unobservable variations $\xi$ (friction, payloads, joint offsets, and wear) never enter any role. Instead, the shared history encoding infers active dynamics from the 50-step history, and the world and value heads distill them into the actor via imagined rollouts, while the deployed actor runs from $H_{\text{recent}}$ in 3.2\,ms per step on one CPU core.

%% file: sec/method/2_learning.tex
\subsection{Pretraining the World--Value Prior Across Diverse Dynamics}
\label{sec:method:learning}

To adapt rapidly when real hardware parameters deviate from nominal simulation, we pretrain dynamics prediction, value estimation, and control jointly via model-based imagination across 61 humanoid designs.

\paragraph{World-model fitting and RMA-style dynamics identification.}
To force the history representation to infer unobservable physical parameters from proprioceptive trajectories, we pair multi-step state prediction~\cite{venkatraman2015multistep} with auxiliary system identification~\cite{yu2017uposi}, inspired by RMA's history-based inference~\cite{kumar2021rma} but supervising the physical parameters directly rather than a latent encoding. From a replayed state, the world model rolls forward open loop for $k{=}8$ steps to suppress compounding drift across longer rollouts, feeding each predicted state back into the history, and minimizes
\begin{equation}
\mathcal{L}_{\mathrm{wm}}=\frac{1}{k}\sum_{j=1}^{k}\big\|e(\hat{s}_{t+j},s_{t+j})\big\|^2+\beta\,\big\|\hat{\xi}-\xi\big\|^2,
\label{eq:wm}
\end{equation}
where $e$ measures size-normalized errors in root and joint positions, orientations, and velocities, and $\beta{=}0.1$ weights an auxiliary decoder (discarded at deployment) that predicts hidden dynamics parameters $\xi$ from $H_{\text{old}}$, updating the context and world-model roles.

\paragraph{Differentiable policy and value optimization.}
Following differentiable model-based policy learning~\cite{deisenroth2011pilco,heess2015svg,hafner2020dreamer,xu2022shac,liao2026supermimic}, starting from replayed states, the action role rolls the world model forward over an imagination horizon of $T{=}32$ steps, computing analytic tracking rewards $r_t$ and termination probabilities $d_t$ from imagined states and the reference motion. The policy maximizes the differentiable return objective
\begin{equation}
J=\sum_{t=0}^{T-1}\gamma^t c_t r_t+\gamma^T c_T V(\hat{s}_T),
\label{eq:actor}
\end{equation}
with $\gamma{=}0.99$ and cumulative survival probability $c_t=\prod_{i<t}(1-d_i)$ (truncating and bootstrapping with $V(\hat{s}_{t+1})$ if a reference clip ends before step $T$). Gradients back-propagate through the 32 imagined steps into the action role while context and world-model weights remain fixed, and the critic $V$ is fitted to $\lambda$-returns~\cite{sutton1988td} ($\lambda{=}0.95$).

\paragraph{Data scaling across diverse robots and dynamics parameters.}
A world model trained on a single robot with standard domain randomization sees only small perturbations around one nominal body and fails under large damping, friction, or actuator shifts. We instead expand training across 61 humanoid robots (each GPU simulates a single design, with per-GPU gradient clipping and equal per-robot weighting). To span a continuous specification space rather than 61 discrete IDs, we augment each robot's nominal specification (masses, armature, PD gains, and limits) with 5\% log-normal tolerance noise in $\kappa_r$, while randomizing hidden dynamics $\xi$ (friction, center of mass, hand payloads, and joint offsets) that never enter $\kappa_r$ (\cref{app:impl}). Retargeting an in-house motion dataset across all 61 robots~\cite{araujo2026gmr} exposes the model to about 8{,}000 robot-hours of diverse physical dynamics, yielding a generalizable world--value prior and a zero-shot cross-embodiment actor.

%% file: sec/method/3_practice.tex
\subsection{Universal Real-World Adaptation}
\label{sec:method:practice}

Because \textsc{URA}'s world and value models require no privileged inputs, they remain with the robot after deployment to turn real-world interaction into rapid policy improvement (\cref{fig:overview}b). After collecting target-robot rollouts (with small action exploration noise during agile skill acquisition), each adaptation round proceeds in two stages at $0.03\times$ the pretraining learning rate:
(1)~\textbf{World-model calibration}, updating the world-model role with the state-prediction loss of \cref{eq:wm} ($\beta{=}0$, as privileged parameters $\xi$ are neither read nor decoded at deployment) for 20 steps on logged target transitions (optionally mixed with nominal simulation transitions when available); and
(2)~\textbf{Imagined policy and critic update}, updating the policy and value function for 30 steps via 32-step imagined rollouts (\cref{eq:actor}) initialized exclusively from states visited by the target robot.
On a known robot, the context role ($M,H$) remains frozen so the body and history encoding does not drift on small buffers (and is fine-tuned only on an unseen morphology). When global root localization is unavailable, reference forcing re-anchors the reference window to the robot's current horizontal ($xy$) or 3D ($xyz$) root position in execution and imagination, enabling proprioceptive-only adaptation.

\paragraph{Off-the-shelf adaptation for external generalist trackers.}
Because imagined rollouts (\cref{eq:actor}) interact with a policy solely through the canonical 31-slot joint action interface, \textsc{URA}'s world--value model serves as an off-the-shelf adaptation engine for generalist trackers outputting joint-space PD targets through a differentiable policy head (\eg, GEAR-SONIC~\cite{luo2026sonic} and ScaleBFM~\cite{zeng2026scalebfm}). We map the external tracker's joint outputs into the active slots of the target robot and back-propagate imagined returns through the frozen context and calibrated world--value model directly into the tracker's trainable weights (with a behavior-cloning anchor~\cite{fujimoto2021td3bc} toward the initial policy to preserve performance on held-out motions, \cref{app:engine}). On hardware, the world--value model and tracker are updated directly on logged real rollouts without simulation replicas in minutes.

%% file: sec/4_experiments.tex
\section{Experiments}
\label{sec:experiments}
\label{sec:exp}

We test whether \textsc{URA} (1)~adapts off-the-shelf trackers on healthy and aged physical hardware (\cref{sec:exp-real}); (2)~adapts trackers, agile skills, and unseen bodies in simulation (\cref{sec:exp-sim-adapt}); (3)~benefits from cross-embodiment pretraining and the unified \textsc{WAV} (\cref{sec:exp-why}); and (4)~yields a zero-shot actor across bodies (\cref{sec:exp-e1}).

\input{sec/experiments/0_setup}
\input{sec/experiments/4_real}
\input{sec/experiments/5_scope}
\input{sec/experiments/3_practice}
\input{sec/experiments/1_tracking}

%% file: sec/experiments/0_setup.tex
\subsection{Setup}
\label{sec:exp-setup}

\begin{figure*}[t]
\centering
\includegraphics[width=\textwidth]{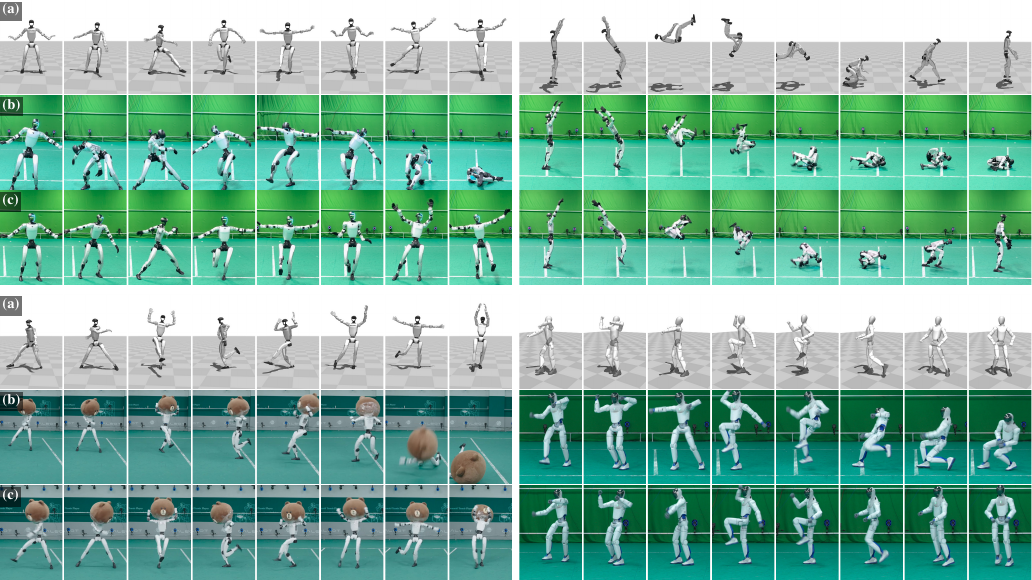}
\caption{\textbf{On-robot adaptation across robots and loads.} (a)~Reference motion and the robot (b)~before and (c)~after adaptation at the same reference times. Top: an aged Unitree G1 on a hard dance (left) and a backflip (right). Bottom: a Unitree G1 wearing a head costume on the same dance (left) and a Galbot ET1 on a dance (right). The backflip is a qualitative example; we report no success rate for it.}
\label{fig:real}
\end{figure*}

\begin{table*}[t]
\centering
\footnotesize
\setlength{\tabcolsep}{4pt}
\caption{\textbf{On-robot adaptation across 12 hardware settings} on a healthy and an aged Unitree~G1. Each tracker adapts on $\sim$5--10\,min of real rollouts (a single walk, LAFAN1, or HumanTracker) and is evaluated on held-out real motions (before $\to$ after, relative change). Bottom ($^\dagger$, not held-out): a specialist tracker trained in simulation for one hard dance, adapted and evaluated on that dance.}
\label{tab:real-matrix}
\begin{tabular*}{\textwidth}{@{\extracolsep{\fill}}ll ccc@{}}
\toprule
Robot \& adaptation data & Policy & MPJPE (cm) $\downarrow$ & G-MPJPE (cm) $\downarrow$ & Joint MAE (rad) $\downarrow$ \\
\midrule
\multirow{2}{*}{Healthy G1, single walk}
 & ScaleBFM  & 3.70 $\to$ 3.60 {\scriptsize($-$3\%)} & 51.5 $\to$ 47.9 {\scriptsize($-$7\%)} & 0.098 $\to$ 0.096 {\scriptsize($-$1\%)} \\
 & SONIC & 3.36 $\to$ 3.28 {\scriptsize($-$3\%)} & 64.6 $\to$ 59.8 {\scriptsize($-$7\%)} & 0.113 $\to$ 0.111 {\scriptsize($-$2\%)} \\
\midrule
\multirow{2}{*}{Healthy G1, LAFAN1}
 & ScaleBFM  & 3.74 $\to$ 3.75 {\scriptsize($\pm$0\%)} & 50.8 $\to$ 41.4 {\scriptsize($-$19\%)} & 0.098 $\to$ 0.098 {\scriptsize($-$1\%)} \\
 & SONIC & 3.53 $\to$ 3.37 {\scriptsize($-$5\%)} & 61.6 $\to$ 58.3 {\scriptsize($-$5\%)} & 0.116 $\to$ 0.110 {\scriptsize($-$6\%)} \\
\midrule
\multirow{2}{*}{Healthy G1, HumanTracker}
 & ScaleBFM  & 3.73 $\to$ 3.58 {\scriptsize($-$4\%)} & 49.0 $\to$ 43.9 {\scriptsize($-$10\%)} & 0.098 $\to$ 0.096 {\scriptsize($-$2\%)} \\
 & SONIC & 3.35 $\to$ 3.35 {\scriptsize($\pm$0\%)} & 69.4 $\to$ 58.2 {\scriptsize($-$16\%)} & 0.113 $\to$ 0.108 {\scriptsize($-$5\%)} \\
\midrule
\multirow{2}{*}{Aged G1, single walk}
 & ScaleBFM  & 3.82 $\to$ 4.14 {\scriptsize($+$8\%)} & 56.6 $\to$ 44.5 {\scriptsize($-$21\%)} & 0.105 $\to$ 0.107 {\scriptsize($+$1\%)} \\
 & SONIC & 4.11 $\to$ 4.00 {\scriptsize($-$3\%)} & 94.8 $\to$ 74.8 {\scriptsize($-$21\%)} & 0.134 $\to$ 0.133 {\scriptsize($\pm$0\%)} \\
\midrule
\multirow{2}{*}{Aged G1, LAFAN1}
 & ScaleBFM  & 3.78 $\to$ 3.60 {\scriptsize($-$5\%)} & 51.1 $\to$ 44.8 {\scriptsize($-$12\%)} & 0.100 $\to$ 0.096 {\scriptsize($-$3\%)} \\
 & SONIC & 4.21 $\to$ 3.96 {\scriptsize($-$6\%)} & 90.9 $\to$ 81.9 {\scriptsize($-$10\%)} & 0.137 $\to$ 0.135 {\scriptsize($-$2\%)} \\
\midrule
\multirow{2}{*}{Aged G1, HumanTracker}
 & ScaleBFM  & 3.96 $\to$ 3.56 {\scriptsize($-$10\%)} & 56.9 $\to$ 48.6 {\scriptsize($-$15\%)} & 0.111 $\to$ 0.100 {\scriptsize($-$10\%)} \\
 & SONIC & 4.23 $\to$ 4.14 {\scriptsize($-$2\%)} & 81.0 $\to$ 74.7 {\scriptsize($-$8\%)} & 0.138 $\to$ 0.145 {\scriptsize($+$5\%)} \\
\midrule
Aged G1, hard dance$^\dagger$
 & Specialist & 4.87 $\to$ 4.62 {\scriptsize($-$5\%)} & 149 $\to$ 46.9 {\scriptsize($-$69\%)} & 0.127 $\to$ 0.121 {\scriptsize($-$5\%)} \\
\bottomrule
\end{tabular*}
\end{table*}

\paragraph{Pretraining and architecture baseline.}
\textsc{URA} is pretrained for 30k updates on 64 RTX 4090 GPUs across 61 humanoid designs on an in-house motion dataset (about 8{,}000 robot-hours of retargeted motion)~\cite{araujo2026gmr}. To isolate our unified sequence architecture, \textsc{Separate} trains three decoupled networks (world model, critic, and actor) following prior model-based trackers~\cite{liao2026supermimic} with the same robots, data, and compute.

\paragraph{Adapted policies and deployment targets.}
Adaptation targets \textsc{URA}'s own actor or one of two independently pretrained G1 trackers, GEAR-SONIC (\textsc{SONIC}~\cite{luo2026sonic}, the strongest public tracker in our HumanTracker evaluation, \cref{tab:humantracker}) and ScaleBFM~\cite{zeng2026scalebfm}. Besides two physical G1 robots, we evaluate in MuJoCo~\cite{todorov2012mujoco} and Isaac Lab~\cite{nvidia2025isaaclab} on a G1 with \emph{worn joints} and under a multi-factor dynamics shift (lower friction, a torso payload, and weaker motor gains, \cref{app:impl}).

\paragraph{Worn-joint protocol.}
To emulate an aged robot whose legs have become stiff and sluggish, each of the eight hip (pitch, roll, yaw) and knee joints of G1 receives an extra passive viscous torque $-2K_d\dot q$, with $K_d$ its nominal PD damping gain. This triples total damping on these joints to $3K_d$, far outside the $[0.7, 1.3]\,K_d$ randomized in pretraining (\cref{app:impl}), without notifying the controller.

\paragraph{Evaluation metrics.}
In simulation, we report tracking success (every tracked body within 0.5\,m of the reference, scaled by robot height across morphologies), local and global mean per-joint position error (MPJPE~\cite{ionescu2014human36m}, G-MPJPE), and joint angle mean absolute error (Joint MAE) on HumanTracker G1~\cite{liu2026humantracker} (2{,}500 clips) and four held-out suites (In-House, LAFAN1~\cite{harvey2020lafan1}, AMASS~\cite{mahmood2019amass}, 100STYLE~\cite{mason2022100style}, \cref{app:impl}). On hardware, we report encoder-based local errors alongside motion-capture global errors.

\paragraph{Time budget.}
Each hardware setting needs 5--10\,min of robot rollouts. On one RTX~5090, a ScaleBFM update round takes 2--13\,min, and the adapted policy runs at 3.2\,ms per step on the robot's CPU.

%% file: sec/experiments/4_real.tex
\subsection{Real-World Adaptation on Healthy and Aged Hardware}
\label{sec:exp-real}
\label{sec:exp-hw}

\begin{table*}[t]
\centering
\footnotesize
\setlength{\tabcolsep}{4pt}
\caption{\textbf{Adapting \textsc{URA} and off-the-shelf trackers in one world--value model.} Each policy adapts on $\sim$10\,min of target rollouts and is evaluated on held-out motions (before $\to$ after, gain or relative change). Adaptation and test motions are a random split of each benchmark; LAFAN1 is evaluated on its 51 test segments with worn joints and on all 75 segments under nominal dynamics. \textsc{URA} observes its global position and the external trackers do not, so G-MPJPE is not comparable across policies.}
\label{tab:universal-bench}
\begin{tabular*}{\textwidth}{@{\extracolsep{\fill}}ll cccc@{}}
\toprule
Benchmark \& setting & Policy & Success (\%) $\uparrow$ & MPJPE (cm) $\downarrow$ & G-MPJPE (cm) $\downarrow$ & Joint MAE (rad) $\downarrow$ \\
\midrule
\multirow{3}{*}{HumanTracker, worn joints}
 & \textsc{URA}   & 58.8 $\to$ 82.1 {\scriptsize($+$23.3)} & 11.64 $\to$ 3.61 {\scriptsize($-$69\%)} & 75.3 $\to$ 12.8 {\scriptsize($-$83\%)} & 0.228 $\to$ 0.128 {\scriptsize($-$44\%)} \\
 & ScaleBFM     & 70.7 $\to$ 83.6 {\scriptsize($+$12.9)} & 3.50 $\to$ 2.25 {\scriptsize($-$36\%)} & 86.1 $\to$ 56.9 {\scriptsize($-$34\%)} & 0.123 $\to$ 0.100 {\scriptsize($-$19\%)} \\
 & SONIC          & 72.5 $\to$ 86.8 {\scriptsize($+$14.3)} & 7.30 $\to$ 2.97 {\scriptsize($-$59\%)} & 119.1 $\to$ 78.7 {\scriptsize($-$34\%)} & 0.174 $\to$ 0.113 {\scriptsize($-$35\%)} \\
\midrule
\multirow{3}{*}{HumanTracker, nominal}
 & \textsc{URA}   & 86.4 $\to$ 86.9 {\scriptsize($+$0.5)} & 2.92 $\to$ 2.83 {\scriptsize($-$3\%)} & 10.3 $\to$ 8.6 {\scriptsize($-$17\%)} & 0.117 $\to$ 0.114 {\scriptsize($-$3\%)} \\
 & ScaleBFM     & 86.4 $\to$ 87.8 {\scriptsize($+$1.4)} & 2.05 $\to$ 1.96 {\scriptsize($-$4\%)} & 49.7 $\to$ 48.6 {\scriptsize($-$2\%)} & 0.093 $\to$ 0.088 {\scriptsize($-$5\%)} \\
 & SONIC          & 89.6 $\to$ 90.3 {\scriptsize($+$0.7)} & 2.58 $\to$ 2.40 {\scriptsize($-$7\%)} & 68.0 $\to$ 68.4 {\scriptsize($+$1\%)} & 0.103 $\to$ 0.101 {\scriptsize($-$2\%)} \\
\midrule
\multirow{3}{*}{LAFAN1, worn joints}
 & \textsc{URA}   & 27.5 $\to$ 41.2 {\scriptsize($+$13.7)} & 17.25 $\to$ 13.01 {\scriptsize($-$25\%)} & 191.9 $\to$ 152.0 {\scriptsize($-$21\%)} & 0.334 $\to$ 0.293 {\scriptsize($-$12\%)} \\
 & ScaleBFM     & 27.5 $\to$ 47.1 {\scriptsize($+$19.6)} & 8.91 $\to$ 4.48 {\scriptsize($-$50\%)} & 215.9 $\to$ 148.8 {\scriptsize($-$31\%)} & 0.267 $\to$ 0.193 {\scriptsize($-$28\%)} \\
 & SONIC          & 23.5 $\to$ 43.1 {\scriptsize($+$19.6)} & 19.26 $\to$ 11.14 {\scriptsize($-$42\%)} & 277.1 $\to$ 225.9 {\scriptsize($-$18\%)} & 0.375 $\to$ 0.299 {\scriptsize($-$20\%)} \\
\midrule
\multirow{3}{*}{LAFAN1, nominal}
 & \textsc{URA}   & 45.3 $\to$ 50.7 {\scriptsize($+$5.4)} & 11.80 $\to$ 9.60 {\scriptsize($-$19\%)} & 147.4 $\to$ 120.9 {\scriptsize($-$18\%)} & 0.278 $\to$ 0.251 {\scriptsize($-$10\%)} \\
 & ScaleBFM     & 69.3 $\to$ 69.3 {\scriptsize($\pm$0.0)} & 2.84 $\to$ 2.88 {\scriptsize($+$1\%)} & 100.4 $\to$ 92.5 {\scriptsize($-$8\%)} & 0.168 $\to$ 0.164 {\scriptsize($-$2\%)} \\
 & SONIC          & 66.7 $\to$ 72.0 {\scriptsize($+$5.3)} & 6.07 $\to$ 4.35 {\scriptsize($-$28\%)} & 192.9 $\to$ 173.0 {\scriptsize($-$10\%)} & 0.223 $\to$ 0.184 {\scriptsize($-$17\%)} \\
\bottomrule
\end{tabular*}
\end{table*}

\begin{figure*}[t]
\centering
\includegraphics[width=\textwidth]{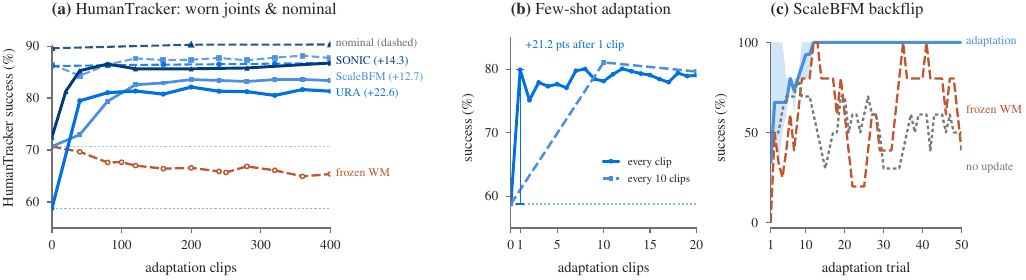}
\caption{\textbf{One world--value engine adapts \textsc{URA} and two external generalist trackers.} (a)~Held-out HumanTracker success with worn joints (solid) and nominal dynamics (dashed). With a frozen world model, ScaleBFM degrades. Legend gains are after 400 clips; \cref{tab:universal-bench} reports 200 clips ($\sim$10\,min). (b)~A single adaptation clip ($\sim$1\,min) already gives most of the gain. (c)~ScaleBFM backflip success under a dynamics shift (five-trial trailing mean).}
\label{fig:engine}
\end{figure*}

\paragraph{Protocol.}
We use two 29-DoF Unitree~G1 robots: a healthy unit and a heavily used aged unit with increased joint friction, backlash, and actuator lag, whose wrist joints are measurably degraded (\cref{app:real}). The healthy unit shows the sim-to-real gap alone, and the aged unit adds wear. On each, SONIC and ScaleBFM adapt inside \textsc{URA}'s world--value model on one of three $\sim$5--10\,min real-data sources (a single continuous walk, a LAFAN1 subset, or a HumanTracker subset), giving $2\times2\times3=12$ settings. Each tracker is evaluated before and after adaptation on 10 held-out LAFAN1 and HumanTracker clips that share no motion with the adaptation data. Both evaluations run within one power cycle to keep the hardware state fixed. Motion capture at 300\,Hz gives global errors, and joint encoders give local and joint-angle errors.

\begin{figure*}[t]
\centering
\includegraphics[width=\textwidth]{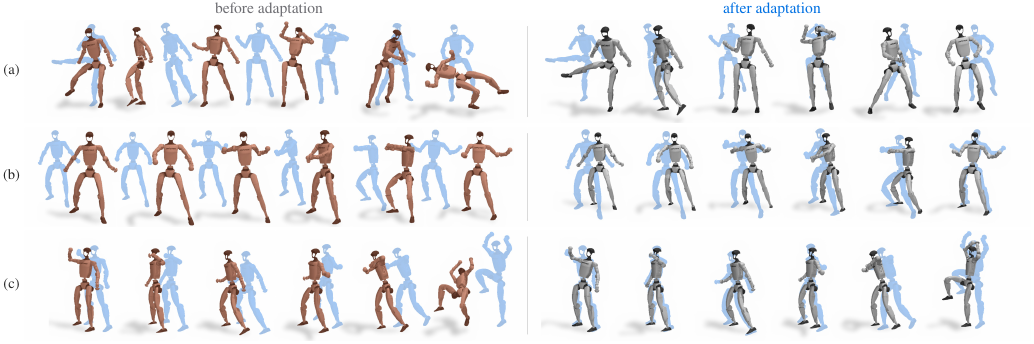}
\caption{\textbf{Real-world dance adaptation, reconstructed from motion capture.} A physical Unitree~G1 on three dances (rows), before (left) and after (right) adaptation; the translucent figure is the reference in the same world frame, so their offset is the robot's global drift. (a)~Before: falls at 26.5\,s; after: the full 70.9\,s dance in one take. (b)~Before: three manual resets after drifting about 3\,m; after: one take, mean drift 1.04\,$\to$\,0.42\,m. (c)~Before: two falls; after: the full 76.3\,s dance without a fall.}
\label{fig:real-ghost}
\end{figure*}

\paragraph{Results.}
Adaptation reduces global error in all 12 settings, by 5--21\% and more on the aged G1, while local and joint errors change only by a few percent (\cref{tab:real-matrix}). A single continuous walk is about as effective as the more diverse LAFAN1 and HumanTracker subsets. A hard-dance specialist also gains: 4\,min of its rollouts cut global error by 69\% (\cref{tab:real-matrix}, \cref{fig:real}).
On three further dances reconstructed from motion capture, adaptation removes the falls and manual resets of the initial tracker (\cref{fig:real-ghost}); \cref{app:real} adds more robots and a continuous recording of an adaptation run.

%% file: sec/experiments/5_scope.tex
\subsection{Adaptation Across Skills and Bodies}
\label{sec:exp-sim-adapt}
\label{sec:exp-engine-main}

\begin{figure*}[t]
\centering
\includegraphics[width=\textwidth]{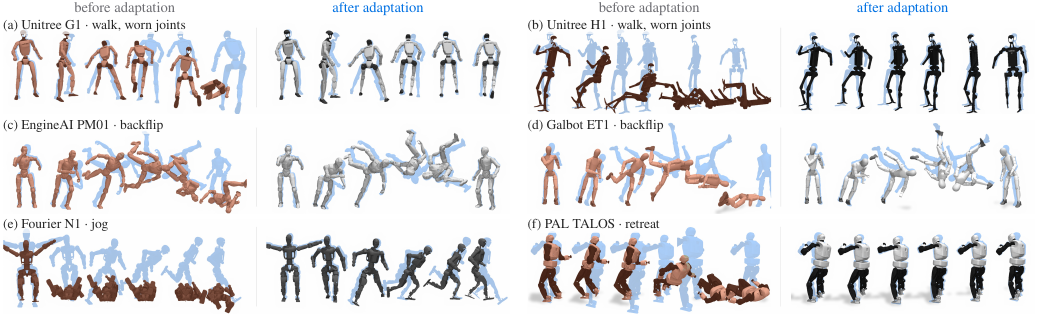}
\caption{\textbf{Adaptation turns failure into success.} Before (left, orange) and after (right) adaptation, with the reference in blue. (a,b)~Walking with worn joints on G1 and H1. (c,d)~Backflips on PM01 and ET1. (e,f)~Unseen Fourier~N1 and PAL~TALOS under a dynamics shift.}
\label{fig:practice}
\label{fig:gallery}
\end{figure*}

\paragraph{Worn joints and benchmarks.}
With worn joints, adapting on $\sim$10\,min of target rollouts lifts held-out HumanTracker success from 58.8\%, 70.7\%, and 72.5\% to \textbf{82.1\%}, \textbf{83.6\%}, and \textbf{86.8\%} for \textsc{URA}, ScaleBFM, and SONIC, and it also helps on LAFAN1 (\cref{tab:universal-bench}, \cref{fig:engine}a). Under nominal dynamics, success also rises to 86.9\%, 87.8\%, and \textbf{90.3\%}. \textsc{URA}, which observes its global position, also cuts its global error by \textbf{83\%}, and a single adaptation clip already lifts it to 79.9\% (\cref{fig:engine}b and \cref{app:engine}).

%% file: sec/experiments/3_practice.tex
\begin{figure*}[t]
\centering
\includegraphics[width=\textwidth]{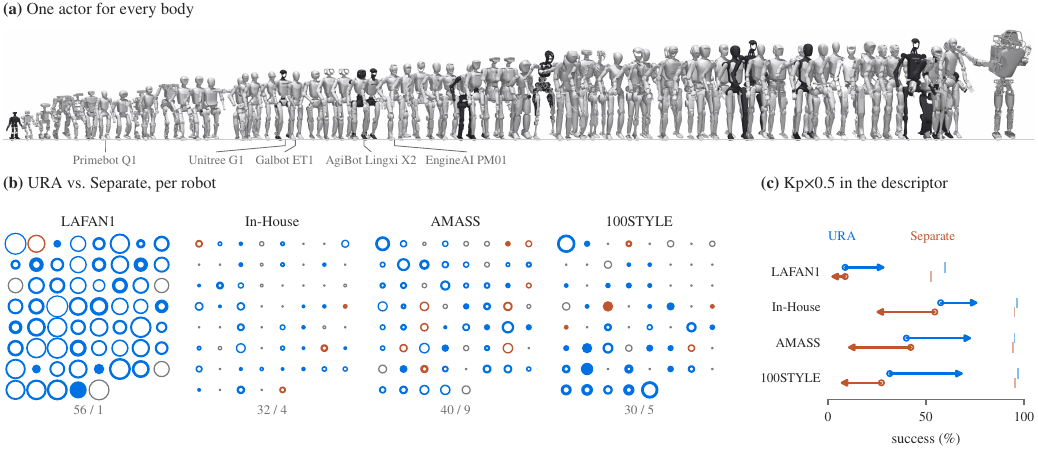}
\caption{\textbf{Cross-embodiment zero-shot control across 61 humanoids.} (a)~The 61 training humanoids and four unseen adaptation bodies at true scale, ordered by height. (b)~Per-robot failure rates of \textsc{URA} (blue, wins) and \textsc{Separate} (orange) on four held-out suites, with win/loss counts (ties omitted). (c)~Zero-shot success under halved joint stiffness ($K_p\times0.5$) before (circle) and after (arrow) updating $\kappa_r$.}
\label{fig:bodies}
\end{figure*}

\paragraph{Agile skills and unseen bodies.}
\label{sec:exp-practice}
Adaptation also turns zero-shot failures into reliable skills (\cref{fig:practice} and \cref{fig:pairs}): success rises in all 14 motion--robot pairs on eight humanoids, four of them unseen in pretraining, with the lowest final success on jogs of the heavy unseen TALOS and Atlas (3--8/30). Seven aerial skills that fail zero-shot (flips on G1, H1, PM01, and ET1) reach 22/30--30/30 successes over the last ten of 50 adaptation trials (4--6\,min of motion per skill) in three seeds (\cref{tab:practice-seeds}), and ScaleBFM's backflip success rises from 54\% to 96\% (\cref{fig:engine}c). On unseen humanoids, 30 trials ($\sim$10\,min) lift Fourier~N1 jogging from 0/15 to 26/30 and PAL~TALOS retreating from 3/15 to 26/30, and adapting a single motion more than doubles held-out success on seven commercial humanoids unseen by the embodiment-held-out variant \textsc{URA}-HO (\cref{sec:exp-zs}) (20.9\% $\to$ \textbf{54.9\%} on In-House clips, \cref{tab:practice-unseen}).

\begin{table}[t]
\centering
\footnotesize
\caption{\textbf{Single-robot \vs multi-robot world--value models} on a G1 with worn joints. (a)~Prediction error on the same state windows. (b)~Adapting ScaleBFM under the same update budget; backflip successes out of 33 under high / low state-estimation noise.}
\label{tab:engine-compare}
\begin{tabular*}{\columnwidth}{@{\extracolsep{\fill}}lcc@{}}
\toprule
 & Single robot & 61 humanoids \\
\midrule
\multicolumn{3}{@{}l}{\textit{(a) Prediction}} \\
Dynamics NSE, before practice $\downarrow$ & 0.941 & \textbf{0.584} \\
Dynamics NSE, after 40 trials $\downarrow$ & 0.613 & \textbf{0.485} \\
Critic TD error $\downarrow$ & 0.964 & \textbf{0.718} \\
\midrule
\multicolumn{3}{@{}l}{\textit{(b) Adapting ScaleBFM}} \\
Return gain $\Delta J$ $\uparrow$ & +0.003 & \textbf{+0.095} \\
Improved probe motions $\uparrow$ & 6/8 & \textbf{8/8} \\
Backflip successes $\uparrow$ & 19 / 28 & \textbf{31 / 30} \\
\bottomrule
\end{tabular*}
\end{table}

\subsection{Why URA Works}
\label{sec:exp-why}

\paragraph{61-robot vs.\ single-robot world model.}
We compare \textsc{URA} with models trained on G1 alone (\cref{tab:engine-compare}).
(1)~\emph{More accurate predictions:} the 61-robot model predicts worn-joint dynamics 37.9\% and values 25.5\% more accurately before practice, and dynamics 20.9\% more accurately on windows after 40 trials.
(2)~\emph{More useful gradients:} when adapting ScaleBFM under the same update budget, it improves all eight probe motions with a $30\times$ larger return gain and lands more backflips.
(3)~\emph{Pretraining and calibration are both needed:} without either, the model gives misleading gradients. Frozen, it lowers ScaleBFM from 70.7\% to 65.4\% (\cref{fig:engine}a), and frozen or trained from scratch, it fails the G1 backflip and N1 jog (0/30, \cref{tab:practice-ablation}). Calibration needs only target rollouts, without simulation replicas, global localization, or noise-free state estimation (\cref{app:practice}).

\paragraph{Unified \textsc{WAV} vs.\ separate networks.}
Sharing one sequence across world, value, and action learns faster than three separate networks (77.5\% \vs 50.6\% success after 1k updates, \cref{tab:sharing}) and grounds the descriptor $\kappa_r$ in physics: under halved joint stiffness, reporting it in $\kappa_r$ lifts \textsc{URA} on AMASS from 40.0\% to \textbf{73.8\%}, whereas \textsc{Separate} drops to 9.5\% (\cref{tab:zs}, bottom).

%% file: sec/experiments/1_tracking.tex
\subsection{Cross-Embodiment Generalization}
\label{sec:exp-e1}
\label{sec:exp-zs-main}

\paragraph{Training bodies.}
One frozen actor controls all 61 training humanoids (18--31 DoF, 3.2--85.2\,kg), with 96.8--99.1\% success on In-House, AMASS, and 100STYLE and 74.3\% on LAFAN1 (\vs 66.4\% for \textsc{Separate}, \cref{tab:e1,fig:bodies}).

\paragraph{Unseen bodies and the descriptor.}
It also transfers zero-shot to 60 unseen generated bodies (64.2--83.7\% success across suites) and to 37 commercial humanoids: \textsc{URA}-HO, pretrained on 72 other bodies (LAFAN1 only), tracks 58.6\% of In-House motions on them (\cref{tab:zs}). Replacing a robot's descriptor with another robot's drops success from 96.5\% to 30.2\%, so control follows $\kappa_r$, not robot identity (\cref{app:conditioning}).

%% file: sec/5_conclusion.tex
\section{Conclusion}
\label{sec:conclusion}

We presented \textsc{URA}, which pretrains a privilege-free world--action--value model across 61 humanoids and keeps it on the robot. Rather than identifying each sim-to-real error, \textsc{URA} learns the real dynamics from the robot's own data: minutes of rollouts calibrate the model, and imagined rollouts improve \textsc{URA}'s actor or off-the-shelf trackers through joint targets. The gains hold on held-out motions of two physical G1s and extend to a hard-dance specialist, aerial skills, and unseen humanoids. Compared with a world model trained on a single robot, the multi-robot model predicts dynamics more accurately and yields larger adaptation gains. As a byproduct, the pretrained actor alone controls all 61 training humanoids and transfers zero-shot to unseen bodies.

%% file: sec/7_supplementary.tex
\clearpage
\setcounter{page}{1}
\maketitlesupplementary
\appendix
\raggedbottom
\setcounter{table}{0}
\renewcommand{\thetable}{S\arabic{table}}
\setcounter{figure}{0}
\renewcommand{\thefigure}{S\arabic{figure}}

\section{Implementation Details}
\label{app:impl}

\paragraph{Evaluation protocol.}
All tracking evaluations run in MuJoCo (adaptation rollouts of agile skills and unseen bodies run in Isaac Lab) at 50\,Hz with each robot's own gains, torque limits, armature, and contact settings, with frozen weights and no reference forcing. After kinematic retargeting quality filtering, our held-out test suites provide an average of 254 clips per robot on In-House, 189 on AMASS, 78 on 100STYLE, and 53 of the 75 held-out 1{,}000-frame segments of subject~4 on LAFAN1 (dance2, fightAndSports1, run2, sprint1, walk2, walk3). Every compared model is evaluated on the exact same per-robot clip set.

\paragraph{Body descriptor.}
Every robot is mapped to 31 joint slots shared by all designs (\cref{fig:morph}). Each slot carries 23 features: an existence flag (1); a one-hot chain index over left leg, right leg, waist, left arm, right arm, and head (6); the depth along the chain divided by the chain length (1); the joint axis (3); the joint position divided by the robot height $h$ (3); the lower limit, upper limit, and default angle (3); the logarithms of $K_p/(Mgh)$, effort$/(Mgh)$, $K_d/(Mgh\sqrt{h/g})$, armature$/(Mh^2)$, and velocity limit$\cdot\sqrt{h/g}$ (5); and the mass of the subtree moved by the joint divided by the total mass $m$ (1). Nine global features give $\log(h/h_{\mathrm{G1}})$, $\log(m/m_{\mathrm{G1}})$, and the thigh, shank, upper-arm, forearm, and torso lengths and the hip and shoulder widths, each divided by $h$. During pretraining, to span a continuous specification space rather than 61 discrete IDs, nominal morphology factors ($K_p$, $K_d$, effort and velocity limits in $[0.7,1.3]$, armature in $[0.5,2]$, and link masses in $[0.8,1.2]$) are scaled across environments and perturbed in $\kappa_r$ by 5\% log-normal tolerance noise, $\exp(0.05\,\epsilon)$ with $\epsilon\sim\mathcal{N}(0,1)$; at evaluation and deployment, $\kappa_r$ is fixed to the nominal URDF specification.

\paragraph{Network.}
Tokens have width 256. Each role (context, world model, action) has 4 layers with 4 attention heads and a feed-forward width of 1{,}024. The reference window contains future frames 0 to 4 and one frame sampled uniformly from frames 5 to 33. The proprioceptive history spans 50 steps, keeping the 10 most recent steps and every fifth step before them. \textsc{URA} has 14.5M trained parameters: 13.6M in the shared sequence (context, world-model, and action roles) and 0.9M in the value head, which reads the shared history context instead of privileged inputs; \textsc{Separate} has 13.3M (world model 8.9M, actor 3.5M, critic 0.9M).

\paragraph{Rewards and termination.}
The tracking reward sums Gaussian kernels on body height (weight 0.5, width 0.3), body position (1.0, 0.3), body rotation (1.0, 0.4), linear velocity (1.0, 1.0), and angular velocity (1.0, 3.14), plus a survival bonus (1.0), an action-rate penalty ($-0.1$), and a joint-limit penalty ($-10$). Position and velocity widths are multiplied by the robot's length scale $r$. An episode terminates when a body deviates from the reference by more than $0.5\,r$ (0.5\,m at G1 scale) or the motion ends.

\paragraph{Randomization.}
Unobservable dynamics parameters $\xi$ (never included in $\kappa_r$ and inferred from history) are randomized per episode: static and dynamic friction in $[0.3,1.6]$ and $[0.3,1.2]$, default joint angle offsets in $\pm0.01$\,rad, torso center-of-mass shifts up to $0.025\,r$ (x) and $0.05\,r$ (y, z), and hand payloads up to 1\,kg (scaled by mass ratio). The unmodeled multi-factor dynamics shift of \cref{sec:exp-setup} sets static/dynamic friction to 0.6/0.5, adds a 4\,kg torso payload, and scales motor gains by 0.85 while keeping $\kappa_r$ at its nominal values.

\paragraph{Optimization.}
The world model, action role, and critic use learning rates of $2\times10^{-4}$, $1\times10^{-4}$, and $2\times10^{-4}$, multiplied by $\sqrt{64}$ for 64 GPUs, with cosine decay to 3\% over the first 78\% of training. Gradients are clipped to norm 1.0 on each GPU and averaged with equal weight per robot. Imagined rollouts add action noise of standard deviation 0.1 and state noise of 0.01\,m on height and 0.05\,m/s on linear velocity.

\paragraph{Deployment consistency.}
Across three state-input sets on each of five robots, the maximum action difference between native CPU PyTorch and the exported ONNX actor is $3.10\times10^{-6}$. Mean differences between stored body trajectories and exact MuJoCo forward kinematics are approximately 0.0002--0.0003\,cm. The exported actor runs in 3.2\,ms per step on a single CPU core, well within the 20\,ms control period.

\section{Real-Robot Experiments}
\label{app:real}

\paragraph{The aged G1.}
The aged G1 is a heavily used unit subject to accumulated wear, such as increased joint friction, backlash, and actuator lag. Its wrist joints are measurably degraded. Running the same official ScaleBFM policy on the same test motions with the same PD gains on both robots and comparing encoder readings with the commanded targets, both wrist pitch joints stay at a fixed reading in over 99\% of frames and barely follow their commands (reading-to-command slope 0.07 and 0.13, \vs 0.95 and 0.97 on the healthy G1), while both wrist yaw joints still reach their targets but respond 4--8$\times$ more slowly than on the healthy G1.

\paragraph{Test set and protocol.}
The held-out real test set contains 10 clips (148.9\,s in total): six walking clips of subject~4 from the LAFAN1 evaluation split (walk2 and walk3, 12.1--18.3\,s each) and four Daily clips from the held-out split of HumanTracker (10.0--17.8\,s each). No adaptation source shares a take with the test set: the single walk is the 261\,s walk1 sequence of LAFAN1 subject~1, the LAFAN1 subset uses training subjects 1, 2, 3, and 5, and the HumanTracker subset is drawn from clips outside its held-out split. Adaptation rollouts are always collected by the policy being adapted, starting from its official initial version. Each policy version plays every test clip twice from its first frame, with no adaptation during testing.
We report three metrics. MPJPE averages the position error of 13 bodies relative to the pelvis with heading removed, computed from the 29 joint encoders and the IMU roll and pitch through forward kinematics. G-MPJPE averages the world-frame error of all 14 bodies, taking the pelvis position and heading from motion capture; the reference is aligned to the robot (horizontal position and heading) at the first frame of a play, so G-MPJPE includes accumulated drift. A play that stops at the edge of the capture area is resumed from just before the stop until the clip ends; each resumed piece is aligned at its own first frame, and the play's errors are averaged over all its frames. Joint MAE averages the absolute angle error over the 29 joints. Motion capture is synchronized with the robot clock by one time offset per robot run, fitted from gyroscope and optical angular velocities; a run is accepted only if the per-segment fits agree within 10\,ms and drift by at most 5\,ms, and a play with a motion-capture gap longer than 50\,ms receives no G-MPJPE. Each cell of \cref{tab:real-matrix} averages over the plays of each clip and then over clips.

\input{sec/appendix/r_real_walk1}

\paragraph{Measurement and per-body breakdown.}
On the physical 29-DoF Unitree~G1 (\cref{sec:exp-real}), the robot executes a 261\,s LAFAN1 walking sequence (13{,}066 frames at 50\,Hz) while tracked at 300\,Hz by an optical motion-capture system synchronized with 50\,Hz onboard joint encoders via 33.3\,ms finite-rotation angular-velocity alignment (correlation $0.966\text{--}0.986$). World-frame link positions are reconstructed from the motion-capture pelvis pose and 29-DoF encoder angles using exact forward kinematics on the G1 model across 13{,}065 matched play frames (99.985\% reference coverage). Horizontal position and heading are aligned at the start of each continuous play segment. \Cref{tab:real-g1-bodyparts} reports the per-link local position error (removing per-frame pelvis translation and yaw) for the 13 non-root tracked bodies (the pelvis is the local origin) before and after four rounds of real-world adaptation.

\begin{table}[!htp]
\centering
\footnotesize
\setlength{\tabcolsep}{4pt}
\caption{\textbf{Per-body local position errors on the physical Unitree G1} before and after four rounds of on-robot adaptation (cm).}
\label{tab:real-g1-bodyparts}
\begin{tabular}{lccc}
\toprule
Tracked Body & Before & After & $\Delta$ (\%) \\
\midrule
Left hip        & 1.27 & \textbf{1.12} & \textbf{$-$11.8} \\
Right hip       & 1.26 & \textbf{1.12} & \textbf{$-$11.8} \\
Left knee       & 3.72 & \textbf{2.91} & \textbf{$-$21.7} \\
Right knee      & 4.10 & \textbf{3.26} & \textbf{$-$20.6} \\
Left ankle      & 6.45 & \textbf{5.36} & \textbf{$-$16.9} \\
Right ankle     & 7.45 & \textbf{6.21} & \textbf{$-$16.6} \\
Torso           & 0.41 & \textbf{0.36} & \textbf{$-$13.5} \\
Left shoulder   & 3.64 & \textbf{3.49} & \textbf{$-$4.1}  \\
Right shoulder  & 3.00 & \textbf{2.75} & \textbf{$-$8.3}  \\
Left elbow      & \textbf{3.86} & 4.02 & $+$4.1           \\
Right elbow     & 2.95 & \textbf{2.83} & \textbf{$-$4.3}  \\
Left wrist      & 4.67 & \textbf{4.55} & \textbf{$-$2.6}  \\
Right wrist     & 3.89 & \textbf{3.37} & \textbf{$-$13.3} \\
\midrule
Local MPJPE (mean over 14 bodies, pelvis $=0$) & 3.33 & \textbf{2.95} & \textbf{$-$11.4} \\
\bottomrule
\end{tabular}
\end{table}

\begin{figure*}[!htp]
\centering
\includegraphics[width=\textwidth]{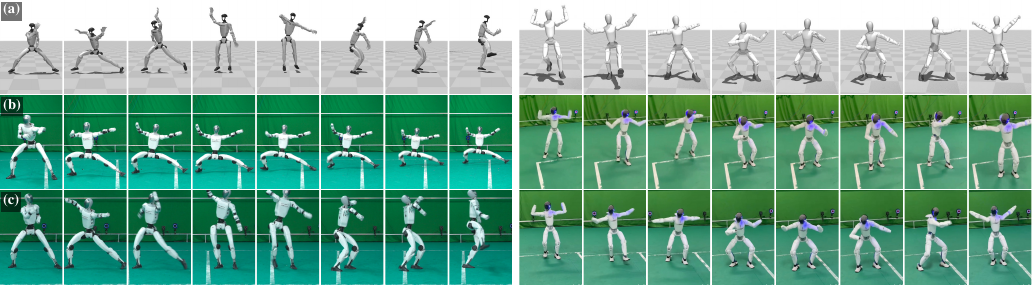}
\caption{\textbf{More on-robot adaptation.} (a)~Reference motion and the robot (b)~before and (c)~after adaptation at the same reference times: a Unitree G1 on a martial-arts sequence (left) and a Galbot ET1 on a dance (right). Before adaptation the G1 stays in the lunge and the ET1 stays upright where the reference squats or raises its arms.}
\label{fig:real-more}
\end{figure*}

\begin{figure*}[!htp]
\centering
\includegraphics[width=\textwidth]{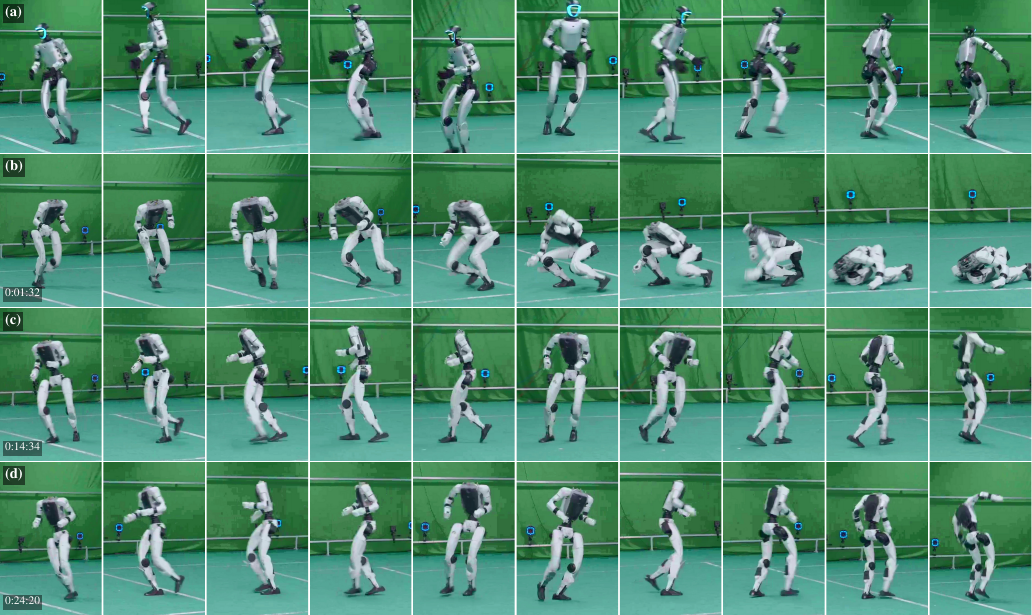}
\caption{\textbf{One adaptation run, recorded in one take.} (a)~A healthy Unitree G1 on the test motion. (b)--(d)~A G1 with software-lowered leg gains on the same motion before adaptation (b) and after one (c) and two (d) rounds of adaptation on its own real rollouts; the test motion is not used for adaptation. Labels give the elapsed time of the experiment. Columns are at the same times after the first step.}
\label{fig:real-onetake}
\end{figure*}

\paragraph{More real-world examples.} \Cref{fig:supp_realworld_walk_dance} (\cref{sec:supp_realworld_qualitative}) shows walking and dancing on five physical humanoid platforms.
\Cref{fig:real-more} adds a martial-arts sequence on the G1 and a dance on the Galbot ET1. \Cref{fig:real-onetake} follows one adaptation run in a single continuous recording: a G1 whose leg gains are lowered in software to emulate wear adapts on its own rollouts and is tested after each round on a motion it does not adapt on.

\input{sec/appendix/c_engine}

\section{Additional Adaptation and Deployment Ablations}
\label{app:practice}

\input{sec/appendix/p_practice_curves}

\begin{table}[!htp]
\centering
\footnotesize
\setlength{\tabcolsep}{4.5pt}
\caption{\textbf{Adaptation ablations} (30 trials; 50 for the G1 backflip). Successes in the final ten trials with a dynamics shift (three seeds, /30) and under nominal dynamics (one seed, /10).}
\label{tab:practice-ablation}
\begin{tabular}{lccc}
\toprule
& \multicolumn{2}{c}{with dynamics gap} & no gap \\
\cmidrule(lr){2-3}\cmidrule(lr){4-4}
Variant & G1 backflip & N1 jog & G1 backflip \\
\midrule
\textsc{URA} (cross-body \textsc{WAV})       & \textbf{29/30} & \textbf{26/30} & \textbf{10/10} \\
Target rollouts only (0 replicas)       & 26/30          & --             & --             \\
Single-G1 world model                   & 26/30          & n/a            & 7/10           \\
World model reset (scratch)             & 0/30           & 0/30           & 0/10           \\
World model frozen                      & 0/30           & 0/30           & 0/10           \\
Simulated replicas only                 & 0/30           & 0/30           & \textbf{10/10} \\
\bottomrule
\end{tabular}
\end{table}

\paragraph{Continuous full-sequence walking adaptation in simulation.}
To mirror the physical Unitree~G1 experiment (\cref{sec:exp-real}), we run the same continuous 261\,s walking protocol (13{,}066 frames, one update after each pass) in MuJoCo with worn joints (\cref{sec:exp-setup}) and without simulation replicas. The initial policy falls at 84\,s during Pass~1 (completion 0.32), and Pass~4 completes \textbf{100\% of the 261\,s sequence}. On the 75 held-out LAFAN1 segments of subject~4, scored with the per-robot tracking evaluation of \cref{app:impl} (as in \cref{tab:e1}; this differs from the HumanTracker evaluation of \cref{tab:universal-bench}, so the success rates of the two are not comparable), success rises from 38.7\% to \textbf{56.0\%} after seven passes and the joint MAE on the walking segments drops from 0.176 to \textbf{0.117\,rad}.

\begin{figure}[!htp]
\centering
\includegraphics[width=\columnwidth]{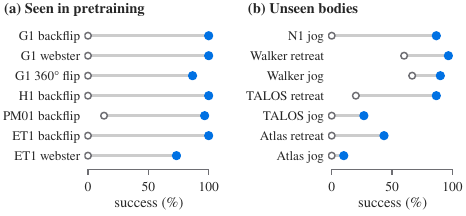}
\caption{\textbf{Adaptation across bodies.} Success in the first five (open) and final ten (filled) adaptation trials, three seeds pooled. (a)~Aerial skills on bodies seen in pretraining (50 trials, nominal dynamics). (b)~Bodies unseen in pretraining (30 trials, dynamics shift).}
\label{fig:pairs}
\end{figure}

\paragraph{Per-seed results on initially failing agile motions and payload adaptation.}
\Cref{fig:pairs} summarizes all 14 adaptation pairs, and \cref{tab:practice-seeds} lists the successful trials of every seed for the seven aerial motion--robot pairs of \cref{sec:exp-practice} (50 trials per seed), together with the unmodeled-payload adaptation tasks on G1 (dancing with a hand payload over 50 trials, and jogging with a 15\,kg torso payload over 30 trials).

\begin{table}[!htp]
\centering
\footnotesize
\setlength{\tabcolsep}{2.8pt}
\caption{\textbf{Adaptation on initially failing agile motions and unmodeled payloads.} Top: 50-trial aerial flips under nominal dynamics across three seeds (first-five and final-ten successes). Bottom: unmodeled payload adaptation on G1 ($^{\ast}$trials 16--30).}
\label{tab:practice-seeds}
\begin{tabular}{llccc}
\toprule
Robot & Motion / Task & Per seed & First 5 & Final 10 \\
\midrule
G1   & backflip & 44 / 43 / 38 & 0/15 & \textbf{30/30} \\
G1   & webster & 41 / 39 / 43 & 0/15 & \textbf{30/30} \\
G1   & 360$^\circ$ flip & 37 / 31 / 30 & 0/15 & 26/30 \\
H1   & backflip & 40 / 43 / 39 & 0/15 & \textbf{30/30} \\
PM01 & backflip & 45 / 43 / 46 & 2/15 & 29/30 \\
ET1  & backflip & 36 / 33 / 35 & 0/15 & \textbf{30/30} \\
ET1  & webster & 35 / 23 / 36 & 0/15 & 22/30 \\
\midrule
G1   & dance + hand payload        & 49/50          & 4/5  & \textbf{10/10} \\
G1   & jog + 15\,kg torso          & 14/15$^{\ast}$ & 1/5 & \textbf{10/10} \\
\bottomrule
\end{tabular}
\end{table}

\paragraph{Unseen commercial designs and humanoid families: single-motion adaptation unlocks whole-robot tracking.}
\Cref{tab:practice-unseen} reports adaptation of \textsc{URA}-HO (\cref{sec:exp-zs}) on seven commercial humanoids excluded from its pretraining (30 trials on a single zero-shot-failing motion, ${\sim}10\,\text{min}$), together with 30-trial adaptation under a dynamics shift (three seeds) on unseen humanoid families (Walker~TienKung~2~Pro and the 93\,kg PAL~TALOS). Adapting on just \textbf{one motion} for 30 trials not only masters that motion (\textbf{24/30--30/30}), but unlocks whole-robot tracking across all held-out evaluation suites in MuJoCo: across the seven unseen robots, mean success rises from \textbf{20.9\% to 54.9\%} on the remaining held-out In-House clips, \textbf{8.7\% to 32.7\%} on unseen AMASS+100STYLE, and \textbf{1.9\% to 11.8\%} on unseen LAFAN1. Jointly adapting the morphology and history context (\emph{adapted context}) outperforms keeping it frozen (\emph{frozen context}, which reaches 50.0\% In-House, 21.4\% AMASS+100STYLE, and 7.3\% LAFAN1), particularly on challenging morphologies such as Noetix~Bumi (0.0\% $\to$ \textbf{25.0\%} In-House and \textbf{27.8\%} AMASS+100STYLE).

\begin{table}[!htp]
\centering
\footnotesize
\setlength{\tabcolsep}{1.7pt}
\caption{\textbf{Adaptation on unseen humanoids} (${\sim}10\,\text{min}$, 30 trials). Top: seven commercial humanoids unseen by \textsc{URA}-HO, adapted on one motion that fails zero-shot (Trials: successful trials among the 30 adaptation trials) and evaluated on held-out suites. Bottom: unseen humanoid families under a dynamics shift.}
\label{tab:practice-unseen}
\begin{tabular}{lcccc}
\toprule
Robot & Trials & In-House & LAFAN1 & AMASS+100S. \\
\midrule
\multicolumn{5}{l}{\textit{Held-out commercial humanoids (1 motion adapted)}} \\
Fourier GR2       & \textbf{30/30} & 40.1 $\to$ \textbf{71.2} & 3.8 $\to$ \textbf{5.8}  & 11.6 $\to$ \textbf{34.1} \\
BXI Elf2          & \textbf{29/30} & 36.1 $\to$ \textbf{83.9} & 1.7 $\to$ \textbf{34.5} & 8.8 $\to$ \textbf{53.6}  \\
RobotEra Star1    & \textbf{28/30} & 4.7 $\to$ \textbf{73.2}  & 0.0 $\to$ \textbf{15.6} & 0.0 $\to$ \textbf{45.5}  \\
Galbot ET1        & \textbf{28/30} & 43.8 $\to$ \textbf{49.8} & 2.0 $\to$ \textbf{5.9}  & 8.6 $\to$ \textbf{25.5}  \\
Noetix Bumi       & \textbf{27/30} & 0.0 $\to$ \textbf{25.0}  & 0.0 $\to$ \textbf{6.7}  & 0.0 $\to$ \textbf{27.8}  \\
Noetix N2         & \textbf{24/30} & 20.0 $\to$ \textbf{26.7} & 3.9 $\to$ \textbf{11.8} & 32.2 $\to$ 25.6          \\
Fourier GR1-T1    & \textbf{24/30} & 1.3 $\to$ \textbf{54.2}  & 2.2 $\to$ 2.2           & 0.0 $\to$ \textbf{17.1}  \\
\textbf{Mean (adapted ctx)}    & \textbf{27.1/30} & 20.9 $\to$ \textbf{54.9} & 1.9 $\to$ \textbf{11.8} & 8.7 $\to$ \textbf{32.7} \\
Mean (frozen ctx)     & 24.3/30        & 20.9 $\to$ 50.0          & 1.9 $\to$ 7.3           & 8.7 $\to$ 21.4           \\
\midrule
\multicolumn{5}{l}{\textit{Unseen families, dynamics shift (3 seeds, first 5 $\to$ final 10)}} \\
Walker TK2 Pro & \multicolumn{2}{l}{retreat: 27 / 27 / 28} & \multicolumn{2}{c}{9/15 $\to$ \textbf{29/30} (9.6\,cm)} \\
Walker TK2 Pro & \multicolumn{2}{l}{jog: 26 / 28 / 23}     & \multicolumn{2}{c}{10/15 $\to$ \textbf{27/30} (15.8\,cm)} \\
PAL TALOS      & \multicolumn{2}{l}{retreat: 22 / 22 / 24} & \multicolumn{2}{c}{3/15 $\to$ \textbf{26/30} (10.9\,cm)} \\
\bottomrule
\end{tabular}
\end{table}

\paragraph{Adaptation without localization.}
With reference forcing, the reference is translated to the robot's current position in the observation, in the success and fall criteria, and in imagination; the \emph{xy} variant removes horizontal position and the \emph{xyz} variant also removes height. \Cref{tab:practice-forcing} reports 30-trial adaptation under nominal dynamics and MuJoCo verification of the adapted policies.

\begin{table}[!htp]
\centering
\footnotesize
\setlength{\tabcolsep}{2.5pt}
\caption{\textbf{Adaptation without global localization} (30 trials). Successes per seed, first-five $\to$ final-ten successes, and tracking error before and after adaptation.}
\label{tab:practice-forcing}
\begin{tabular}{llcccc}
\toprule
Task & Forcing & Successes & First 5 $\to$ final 10 & Trial 0 & Trial 30 \\
\midrule
G1 backflip & xy  & 25 / 24 & 1/10 $\to$ \textbf{20/20} & fails & \textbf{3.6\,cm} \\
G1 backflip & xyz & 25 / 24 & 0/10 $\to$ \textbf{20/20} & fails & \textbf{4.6\,cm} \\
G1 webster  & xyz & 25      & 1/5 $\to$ \textbf{10/10}  & fails & \textbf{5.2\,cm} \\
H1 backflip & xyz & 23      & 1/5 $\to$ \textbf{10/10}  & fails & \textbf{7.8\,cm} \\
\bottomrule
\end{tabular}
\end{table}

\paragraph{Hardware-readiness ablations and adaptation progression.}
\Cref{tab:practice-deploy-ablations} summarizes four sets of ablations verifying that adaptation operates reliably under realistic hardware constraints:
\begin{enumerate}
    \item \emph{Zero simulation replicas:} Training the world model and policy exclusively on target-robot rollouts (0 nominal simulation replicas) matches or slightly exceeds the 8-replica baseline on worn-joint HumanTracker for \textsc{URA} (\textbf{82.1\%} \vs 81.5\%), ScaleBFM (\textbf{77.0\%} \vs 76.3\% in a separate matched pair of runs), and SONIC~1.1 (\textbf{86.8\%} \vs 85.5\%), and for ScaleBFM on G1 backflips (\textbf{49/50} \vs 48.0/50).
    \item \emph{State-estimation drift and noise:} Adding random-walk velocity bias, integrated horizontal drift, and height noise to the world model's state inputs (\emph{Low}: $0.05$\,m/s noise, $0.03$\,m/s bias; \emph{High}: $0.15$\,m/s noise, $0.10$\,m/s bias) changes G1 backflip success by at most half a trial (\textbf{48.5/50} and 47.5/50 \vs 48.0/50) and worn-joint HumanTracker success by at most 0.5 points (\textbf{83.6\%} and 82.8\% \vs 83.1\%).
    \item \emph{Small imagination batches:} Reducing the world-model and imagination batch sizes from $1{,}024 / 1{,}024$ to $32 / 16$ and $16 / 8$ leaves final-ten-trial G1 backflip success unchanged (\textbf{29/30} at batch 8 \vs 29/30 at batch 1{,}024).
    \item \emph{Rapid progression with worn joints:} On HumanTracker with worn joints, \textsc{URA} jumps from 58.8\% to \textbf{79.9\%} (local MPJPE 11.64 to 4.30\,cm) after a single adaptation clip and reaches \textbf{82.1\%} (\textbf{3.61\,cm} local MPJPE, \textbf{12.8\,cm} G-MPJPE) after $\sim$10 minutes of adaptation; similarly, SONIC~1.1 jumps from 72.5\% to \textbf{82.3\%} after one pass of a single walking sequence and reaches \textbf{86.8\%} (\textbf{2.97\,cm} local MPJPE) after $\sim$10 minutes of adaptation while improving nominal retention from 89.6\% to \textbf{90.3\%}.
\end{enumerate}

\paragraph{Adapting large external policies.}
When adapting external trackers such as ScaleBFM and SONIC inside \textsc{URA}'s \textsc{WAV}, we map the tracker's joint-space PD outputs into the active slots of the target robot, keep the motion encoder frozen (for encoder--decoder policies such as SONIC~1.1), and update the action head/decoder with imagined policy gradients. Adaptation does not reduce nominal success of either tracker on HumanTracker or LAFAN1 (\cref{tab:universal-bench}).

\begin{table*}[t]
\centering
\footnotesize
\setlength{\tabcolsep}{5pt}
\caption{\textbf{Deployment ablations and adaptation progression} on G1 backflips and HumanTracker G1 with worn joints. Each block is a separate set of runs and is compared within the block; in the bottom block, each cell reports \textsc{URA} / ScaleBFM / SONIC~1.1.}
\label{tab:practice-deploy-ablations}
\begin{tabular}{llcc}
\toprule
Ablation Group & Setting & Outcome & Metric \\
\midrule
\multirow{5}{*}{\shortstack[l]{Simulation\\replicas}}
 & \textsc{URA}, 8 vs.\ \textbf{0 replicas} (HT, worn joints) & 81.5\% $\to$ \textbf{82.1\%} & HT success \\
 & ScaleBFM, 8 vs.\ \textbf{0 replicas} (HT, worn joints) & 76.3\% $\to$ \textbf{77.0\%} & HT success \\
 & SONIC, 8 vs.\ \textbf{0 replicas} (HT, worn joints) & 85.5\% $\to$ \textbf{86.8\%} & HT success \\
 & \textsc{URA}, 8 vs.\ \textbf{0 replicas} (G1 backflip) & 29/30 $\to$ 26/30 & Final-10 succ. \\
 & ScaleBFM, 8 vs.\ \textbf{0 replicas} (G1 backflip) & 48.0/50 $\to$ \textbf{49.0/50} & Backflip succ. \\
\midrule
\shortstack[l]{World model}
 & ScaleBFM, frozen world model (HT, worn joints) & 70.7\% $\to$ 65.4\% & HT success \\
\midrule
\multirow{3}{*}{\shortstack[l]{Estimator\\drift \& noise}}
 & Exact state (motion capture)             & 48.0/50 \,/\, 83.1\% & Backflip / HT, worn joints \\
 & Low estimator drift \& noise             & \textbf{48.5/50} \,/\, \textbf{83.6\%} & Backflip / HT, worn joints \\
 & High estimator drift \& noise            & 47.5/50 \,/\, 82.8\% & Backflip / HT, worn joints \\
\midrule
\multirow{3}{*}{\shortstack[l]{Batch size\\(WM / imag.)}}
 & $1{,}024 \;/\; 1{,}024$ (default)        & \textbf{29 / 30} & Backflip final-10 \\
 & $32 \;/\; 16$                            & 28 / 30 & Backflip final-10 \\
 & $16 \;/\; 8$                             & \textbf{29 / 30} & Backflip final-10 \\
\midrule
\multirow{3}{*}{\shortstack[l]{Adaptation\\progression\\(HT, worn joints)}}
 & Before adaptation (frozen)                 & 58.8\% / 70.7\% / 72.5\% & 11.64 / 3.50 / 7.30\,cm \\
 & Few-shot (1 clip / one 261\,s walk)   & \textbf{79.9\%} / -- / \textbf{82.3\%} & 4.30 / -- / 4.32\,cm \\
 & After adaptation ($\sim$10\,min)           & \textbf{82.1\%} / \textbf{83.6\%} / \textbf{86.8\%} & \textbf{3.61} / \textbf{2.25} / \textbf{2.97\,cm} \\
\bottomrule
\end{tabular}
\end{table*}

\input{sec/appendix/e_actor}

\section{Additional Tracking and Architecture Results}
\label{app:tracking}

\paragraph{Training on LAFAN1 alone.}
To test whether the advantage of the shared world--action--value model depends on the training corpus, we train both architectures on LAFAN1 only across the 61 robots (\cref{tab:lafan-only}). \textsc{URA} achieves higher success and lower tracking error across all four suites, and trained on LAFAN1 alone it still generalizes zero-shot to the held-out In-House, AMASS, and 100STYLE suites.

\begin{table}[!htp]
\centering
\footnotesize
\setlength{\tabcolsep}{4.5pt}
\caption{\textbf{Training on LAFAN1 alone across 61 humanoids} (success rate, \%; G-MPKPE in cm over successful motions in parentheses). W/L: robots on which \textsc{URA} is better / worse.}
\label{tab:lafan-only}
\begin{tabular}{lccc}
\toprule
Suite & \textsc{Separate} & \textsc{URA} & W/L \\
\midrule
In-House & 98.7 (7.2) & \textbf{98.8} (\textbf{6.4}) & 20/15 \\
LAFAN1   & 75.6 (8.9) & \textbf{79.5} (\textbf{8.4}) & 42/11 \\
AMASS    & 89.9 (7.7) & \textbf{91.3} (\textbf{7.0}) & 44/11 \\
100STYLE & 96.6 (10.1) & \textbf{96.9} (\textbf{9.1}) & 18/11 \\
\bottomrule
\end{tabular}
\end{table}

\section{Additional Descriptor Results}
\label{app:descriptor}

\input{sec/appendix/a_conditioning}
\input{sec/appendix/b_payload}

\paragraph{Moderate stiffness changes.}
\Cref{tab:kp-full} scales joint stiffness by 0.7 and 1.5 on the eight probe robots and updates the descriptor accordingly. \textsc{URA} stays at its nominal level on every suite, while \textsc{Separate} loses 5 to 20 points.

\begin{table}[!htp]
\centering
\footnotesize
\setlength{\tabcolsep}{3pt}
\caption{\textbf{Stiffness changes with the updated descriptor} (success, \%; 8 probe robots, 50 clips per suite).}
\label{tab:kp-full}
\begin{tabular}{llcccc}
\toprule
$K_p$ scale & Method & In-House & LAFAN1 & AMASS & 100STY. \\
\midrule
\multirow{2}{*}{1.0} & \textsc{Separate} & 95.3 & 52.5 & 94.2 & 95.5 \\
 & \textsc{URA} & \textbf{96.5} & \textbf{59.7} & \textbf{95.2} & \textbf{97.0} \\
\midrule
\multirow{2}{*}{0.7} & \textsc{Separate} & 90.5 & 33.0 & 89.5 & 82.7 \\
 & \textsc{URA} & \textbf{96.5} & \textbf{56.8} & \textbf{94.5} & \textbf{96.8} \\
\midrule
\multirow{2}{*}{1.5} & \textsc{Separate} & 89.2 & 35.8 & 88.0 & 82.5 \\
 & \textsc{URA} & \textbf{96.5} & \textbf{58.2} & \textbf{95.0} & \textbf{97.5} \\
\bottomrule
\end{tabular}
\end{table}

\section{Robots}
\label{app:robots}

\begin{figure*}[p]
\centering
\includegraphics[width=\textwidth,height=0.94\textheight,keepaspectratio]{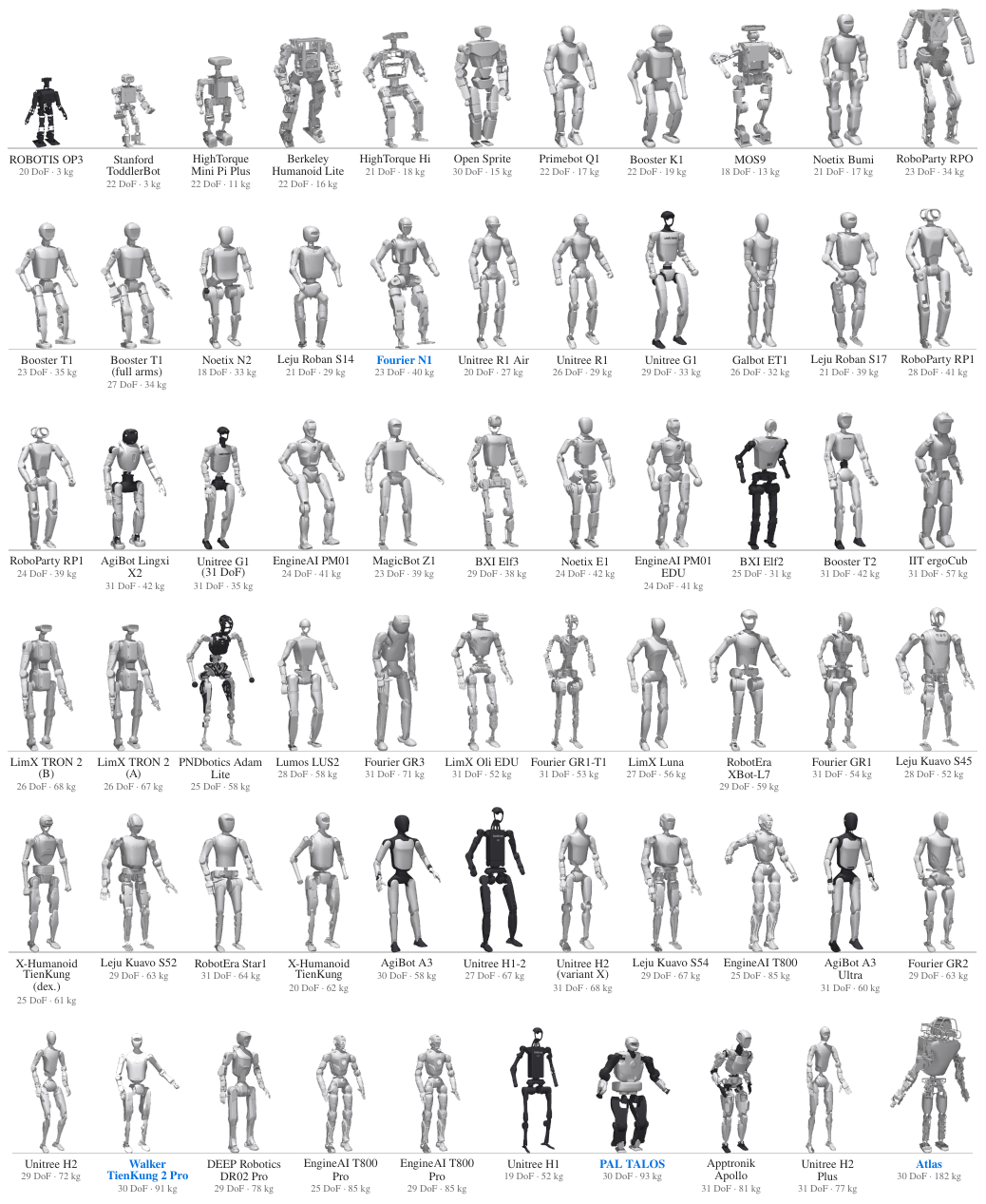}
\caption{\textbf{All bodies in this paper:} the 61 training humanoids and the four unseen adaptation bodies (blue), sorted by height, with controlled DoF and mass. Robots within a row are drawn to scale.}
\label{fig:robot-gallery}
\label{tab:robots}
\end{figure*}

\Cref{fig:robot-gallery} shows the 61 humanoid designs used for training and the four unseen bodies used for adaptation. The 61 training designs span 18 to 31 controlled joints and 3.2 to 85.2\,kg. DoF counts the joints controlled by the policy; hand and finger joints are held fixed. Zero-shot and adaptation results on unseen commercial humanoids (\cref{tab:zs,tab:practice-unseen}) use the separate \textsc{URA}-HO model, whose pretraining excludes them (\cref{sec:exp-zs}).

\section{Agile Motions across Embodiments}
\label{app:agile}

\begin{figure*}[p]
\centering
\includegraphics[width=\textwidth,height=0.94\textheight,keepaspectratio]{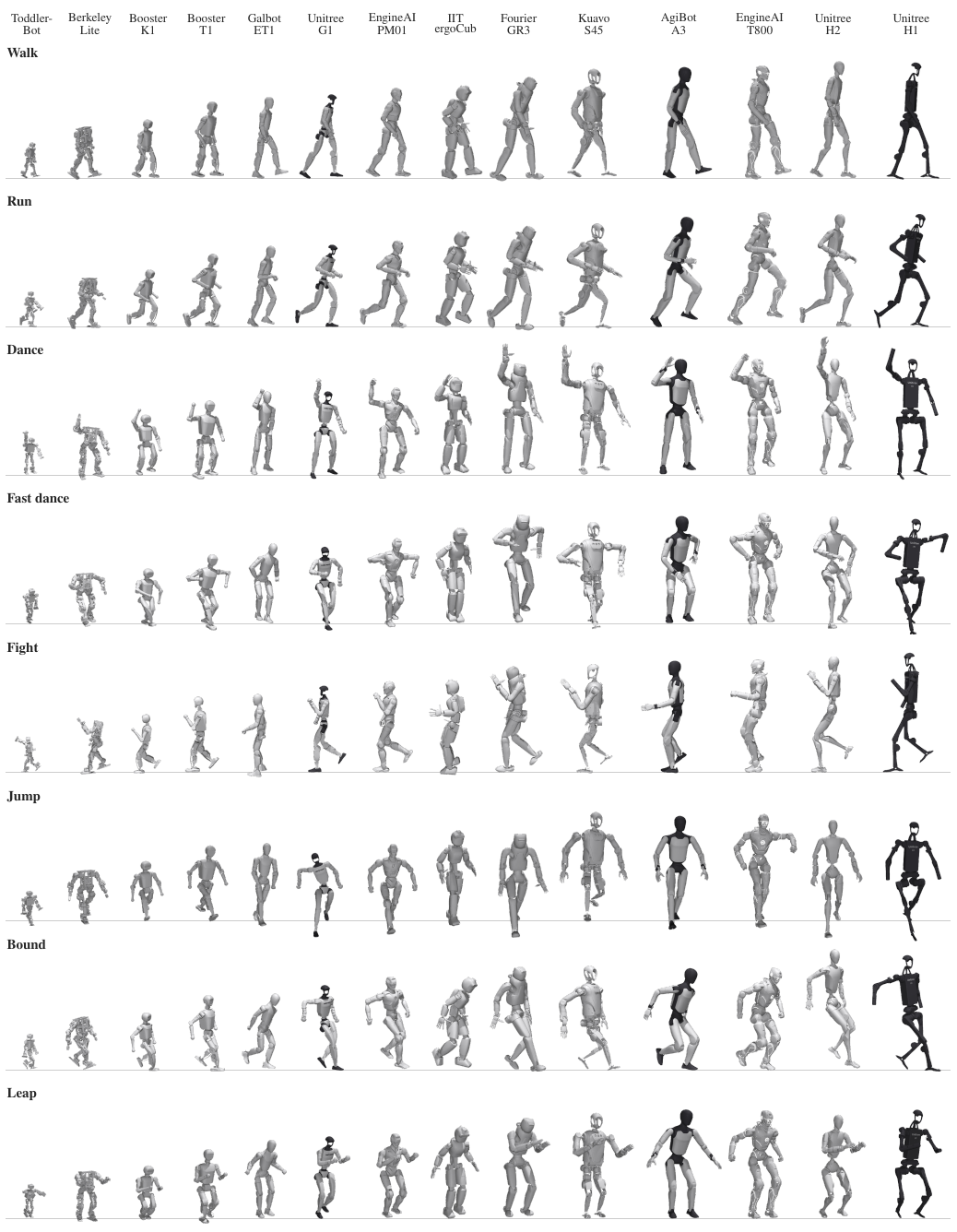}
\caption{\textbf{One frozen policy, fourteen bodies, eight motions.} Each row shows the same instant of a LAFAN1 clip on every robot, at true relative scale, from MuJoCo rollouts of one \textsc{URA} checkpoint without robot-specific training.}
\label{fig:motion-matrix}
\end{figure*}

\Cref{fig:motion-matrix} shows the same frozen \textsc{URA} policy performing eight LAFAN1 motions on fourteen humanoids from 3 to 85\,kg; every shown rollout tracks the whole clip.

\input{sec/appendix/j_agile_motions}

\input{sec/appendix/n_ndm}

\input{sec/appendix/k_extra}

%% file: sec/appendix/r_real_walk1.tex
\paragraph{Long-sequence walking study on one G1.}
Before the main real-robot matrix (\cref{sec:exp-real}), we ran a single long-sequence study.
We deploy the adaptation loop on a physical 29-DoF Unitree~G1 executing a 261\,s LAFAN1 walking sequence (13{,}066 reference frames at 50\,Hz), pairing a strong initial G1 actor (initialized from ScaleBFM~\cite{zeng2026scalebfm}) with \textsc{URA}'s pretrained world--value model. Using only real-hardware rollouts collected on the physical floor with zero simulation replicas, the controller adapts for four rounds (2--13\,min per update round on one GPU, \cref{sec:exp-setup}). We evaluate the policy before and after adaptation with optical motion capture and the joint encoders (measurement details at the end of this section).

\Cref{tab:real-g1} shows that four rounds of real-world adaptation improve all global, root, and lower-limb tracking metrics (and 12 of the 13 non-root bodies; \cref{tab:real-g1-bodyparts}). Mean global body position error (G-MPJPE) drops from 93.16\,cm to \textbf{72.32\,cm} (\textbf{$-$22.4\%}), while 95th-percentile global error (P95) drops from 264.03\,cm to \textbf{169.91\,cm} (\textbf{$-$35.6\%}). Root height MAE decreases by \textbf{24.6\%} (2.22 to 1.67\,cm), and root heading drift (yaw MAE) is nearly cut in half, falling by \textbf{44.7\%} (from $4.40^\circ$ to $2.44^\circ$), with 3D root orientation error reduced by \textbf{25.3\%} ($7.44^\circ$ to $5.56^\circ$). In local coordinates, local MPJPE drops by \textbf{11.4\%} (3.33 to 2.95\,cm), end-effector error drops by \textbf{13.2\%} (5.62 to 4.88\,cm), and 29-joint angle MAE and RMSE decrease by \textbf{13.4\%} ($5.79^\circ$ to $5.02^\circ$) and \textbf{15.1\%} ($7.59^\circ$ to $6.45^\circ$). Gains are largest on the load-bearing lower limbs that govern ground contact and propulsion: left and right knee errors fall by \textbf{21.7\%} and \textbf{20.6\%}, ankle errors by \textbf{16.9\%} and \textbf{16.6\%}, and hip errors by \textbf{11.8\%} (\cref{tab:real-g1-bodyparts}).

In simulation with worn joints, the same protocol takes the policy from falling during the first pass to completing the full sequence, and the gains carry over to held-out LAFAN1 motions (\cref{app:practice}).

\begin{table}[!htp]
\centering
\footnotesize
\setlength{\tabcolsep}{2.8pt}
\caption{\textbf{On-robot adaptation on a physical Unitree G1} across a 261\,s walking sequence (lower is better; per-body breakdown in \cref{tab:real-g1-bodyparts}).}
\label{tab:real-g1}
\begin{tabular}{llccc}
\toprule
Group & Metric $\downarrow$ & Before & After & $\Delta$ (\%) \\
\midrule
\multirow{4}{*}{Global}
 & G-MPJPE mean (cm) & 93.16  & \textbf{72.32}  & \textbf{$-$22.4} \\
 & G-MPJPE P95 (cm) & 264.03 & \textbf{169.91} & \textbf{$-$35.6} \\
 & Root height MAE (cm) & 2.22   & \textbf{1.67}   & \textbf{$-$24.6} \\
 & Root yaw MAE ($^\circ$) & 4.40   & \textbf{2.44}   & \textbf{$-$44.7} \\
\midrule
\multirow{5}{*}{Local}
 & Local MPJPE (cm) & 3.33   & \textbf{2.95}   & \textbf{$-$11.4} \\
 & End-effector (cm) & 5.62   & \textbf{4.88}   & \textbf{$-$13.2} \\
 & Joint angle RMSE ($^\circ$) & 7.59   & \textbf{6.45}   & \textbf{$-$15.1} \\
 & L\,/\,R knee (cm) & 3.72\,/\,4.10 & \textbf{2.91}\,/\,\textbf{3.26} & \textbf{$-$21.7}\,/\,\textbf{$-$20.6} \\
 & L\,/\,R ankle (cm) & 6.45\,/\,7.45 & \textbf{5.36}\,/\,\textbf{6.21} & \textbf{$-$16.9}\,/\,\textbf{$-$16.6} \\
\bottomrule
\end{tabular}
\end{table}

%% file: sec/appendix/c_engine.tex
\section{World--Value Engine: Full Results}
\label{app:engine}
\label{sec:exp-engine}

Because \textsc{URA}'s world and value models communicate with any policy through the canonical 31-slot action interface (\cref{sec:method:practice}), they form a general-purpose, differentiable adaptation engine. We evaluate whether this single pretrained world--value engine improves both \textsc{URA}'s own cross-embodiment actor and two independently pretrained model-free PPO generalist trackers (ScaleBFM~\cite{zeng2026scalebfm} and GEAR-SONIC~v1.1, \textsc{SONIC~1.1}~\cite{luo2026sonic}) across held-out test motions on HumanTracker G1 and LAFAN1 under both worn-joint and nominal dynamics (\cref{fig:engine,tab:universal-bench}).

\paragraph{Adapting \textsc{URA}, ScaleBFM, and SONIC with worn joints and nominal dynamics.}
With worn joints (\cref{sec:exp-setup}), zero-shot HumanTracker success drops to 58.8\% for \textsc{URA}, 70.7\% for ScaleBFM, and 72.5\% for SONIC (GEAR-SONIC v1.1~\cite{luo2026sonic}). Adapting each policy inside \textsc{URA}'s world--value model on $\sim$10 minutes of target rollouts raises held-out success to \textbf{82.1\%}, \textbf{83.6\%}, and \textbf{86.8\%} (\cref{tab:universal-bench}); \textsc{URA} already reaches \textbf{79.9\%} after a single adaptation clip (\cref{fig:engine}b). If the world model is instead held frozen while ScaleBFM is updated (\emph{frozen WM}), success \emph{degrades} from 70.7\% to 65.4\%, so the gain comes from online world-model calibration. Adapting SONIC~1.1 on a single walking sequence already lifts its worn-joint HumanTracker success to \textbf{82.3\%}.

The same pattern holds across the other settings in \cref{tab:universal-bench}:
\begin{itemize}
    \item \emph{Nominal dynamics:} adaptation does not cost nominal performance. Nominal HumanTracker success rises to 86.9\% (\textsc{URA}), 87.8\% (ScaleBFM), and \textbf{90.3\%} (SONIC~1.1); adapting \textsc{URA} directly under nominal dynamics reaches 87.0\% (\cref{tab:humantracker}).
    \item \emph{LAFAN1:} with worn joints, adapting on $\sim$10 minutes of LAFAN1 rollouts raises held-out success by 13.7--19.6 points and cuts local MPJPE by 25--50\% for all three trackers; adapting SONIC~1.1 on this subset alone transfers to worn-joint HumanTracker (72.5\% $\to$ \textbf{85.7\%}, three seeds). Under nominal dynamics, \textsc{URA} and SONIC~1.1 gain 5.4 and 5.3 points, and ScaleBFM keeps its 69.3\% success with 8\% lower G-MPJPE.
    \item \emph{Local vs.\ global error:} MPJPE aligns the pelvis horizontally at every frame, whereas G-MPJPE removes only the initial horizontal offset. \textsc{URA} observes its global root state and reduces G-MPJPE in every setting ($-$83\% on worn-joint HumanTracker). ScaleBFM and SONIC~1.1 act in local coordinates; their G-MPJPE drops in seven of eight settings, and the one increase ($+$1\% for SONIC~1.1 on nominal HumanTracker) reflects horizontal drift over longer surviving rollouts.
    \item \emph{G1 backflip with an external policy (\cref{fig:engine}c):} under a dynamics shift, ScaleBFM succeeds in 54\% of trials when frozen and 62\% with a frozen world model, but \textbf{96\%} with online calibration (144 of 150 trials over three seeds, including all 120 attempts over trials 11--50).
\end{itemize}

\begin{table}[t]
\centering
\footnotesize
\setlength{\tabcolsep}{5pt}
\caption{\textbf{HumanTracker G1 benchmark}~\cite{liu2026humantracker}. Adaptation inside \textsc{URA}'s \textsc{WAV} improves the success rate and joint error of \textsc{URA}, ScaleBFM, and SONIC~1.1. Rows above the line: official HumanTracker evaluations of released trackers.}
\label{tab:humantracker}
\begin{tabular}{lccc}
\toprule
Method & Bodies & Succ. (\%)\,$\uparrow$ & Joint MAE (rad)\,$\downarrow$ \\
\midrule
SONIC 1.1~\cite{luo2026sonic}                & 1  & \textbf{89.60} & 0.1035 \\
HEFT~\cite{liu2026heft}                      & 1  & 88.08 & \textbf{0.0625} \\
MimicLite 1.1~\cite{robotparty2026mimiclite} & 1  & 77.96 & 0.0898 \\
SuperMimic~\cite{liao2026supermimic}       & 1  & 80.28 & 0.0807 \\
ScaleBFM~\cite{zeng2026scalebfm}           & 1  & 86.44 & 0.0934 \\
\midrule
G1-only \textsc{WAV} (ours)                 & 1  & 85.08 & 0.1347 \\
\textsc{URA} (zero-shot)                     & 61 & 86.44 & 0.1173 \\
\textsc{URA} + adaptation                      & 61 & 87.00 & 0.1086 \\
ScaleBFM + \textsc{WAV}                    & 61$\to$1 & 87.80 & \textbf{0.0882} \\
SONIC 1.1 + \textsc{WAV}                     & 61$\to$1 & \textbf{90.32} & 0.1013 \\
\bottomrule
\end{tabular}
\end{table}

\paragraph{Why multi-robot pretraining beats a single-robot world model.}
\Cref{tab:engine-compare} compares \textsc{URA}'s \textsc{WAV} with single-robot models on a G1 with worn joints. For prediction, the baseline is a \textsc{WAV} pretrained for 30k updates on G1 motions only, and both models are evaluated on identical state windows collected before practice and after 40 practice trials. Cross-embodiment pretraining reduces the 32-step open-loop normalized squared error (NSE) of the dynamics from 0.941 to \textbf{0.584} ($-$37.9\%) before practice and from 0.613 to \textbf{0.485} ($-$20.9\%) on the later windows, and reduces the critic's TD error from 0.964 to \textbf{0.718}. For adaptation, the baseline is a world model and critic trained for 30k steps on G1 transitions. Starting from the same ScaleBFM actor with the same update budget, \textsc{URA}'s model improves all eight target probe motions with a $30\times$ larger mean return gain ($\Delta J={+}0.0946$ \vs ${+}0.0030$) and lands more backflips (31 \vs 19 of 33 under high estimator noise, 30 \vs 28 under low noise). With full adaptation, ScaleBFM then reaches \textbf{87.80\%} success and \textbf{0.0882\,rad} joint MAE (\cref{tab:humantracker}).

%% file: sec/appendix/p_practice_curves.tex
\begin{figure*}[t]
\centering
\includegraphics[width=\textwidth]{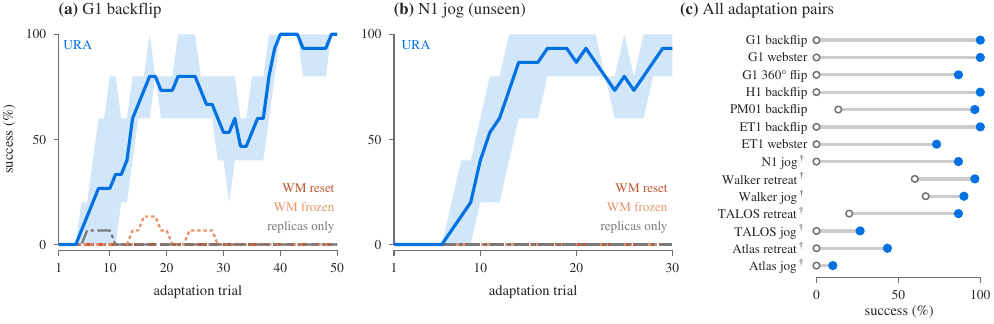}
\caption{\textbf{Adaptation ablations and success across motion--robot pairs.} (a)~G1 backflip (50 trials) and (b)~unseen Fourier~N1 jog (30 trials) under a dynamics shift (five-trial trailing mean and range over three seeds): \textsc{URA} reaches 29/30 and 26/30 in the final ten trials, whereas resetting, freezing, or training the world model on simulator replicas alone fails (0/30). (c)~Success in the first five (open) vs.\ final ten (filled) trials across all adaptation tasks ($\dagger$~unseen body).}
\label{fig:practice-n1}
\label{fig:practice-curves}
\end{figure*}

%% file: sec/appendix/e_actor.tex
\section{The Zero-Shot Actor: Full Results}
\label{app:actor}

\begin{table}[!htp]
\centering
\footnotesize
\setlength{\tabcolsep}{3.2pt}
\caption{\textbf{One model across 61 humanoids.} Both models use the same robots, data, randomization, and compute. Success is averaged over the 61 robots, errors (cm) over successful motions.}
\label{tab:e1}
\begin{tabular}{lcccccc}
\toprule
 & \multicolumn{2}{c}{Succ. (\%) $\uparrow$} & \multicolumn{2}{c}{G-MPKPE $\downarrow$} & \multicolumn{2}{c}{L-MPKPE $\downarrow$} \\
\cmidrule(lr){2-3}\cmidrule(lr){4-5}\cmidrule(lr){6-7}
Suite & Sep. & Ours & Sep. & Ours & Sep. & Ours \\
\midrule
In-House & 98.8 & \textbf{99.1} & 6.3 & \textbf{5.5} & 3.5 & \textbf{3.2} \\
LAFAN1   & 66.4 & \textbf{74.3} & 9.3 & \textbf{8.3} & 4.8 & \textbf{4.5} \\
AMASS    & 95.5 & \textbf{96.8} & 7.3 & \textbf{6.5} & 4.2 & \textbf{3.9} \\
100STYLE & 96.0 & \textbf{98.0} & 9.3 & \textbf{7.9} & 4.4 & \textbf{4.1} \\
\bottomrule
\end{tabular}
\end{table}

\begin{table}[!htp]
\centering
\footnotesize
\setlength{\tabcolsep}{2.8pt}
\caption{\textbf{Role-sharing ablations} (G1). Pretraining success (\%) and body tracking error (cm, first ten $\to$ final ten trials) during 50-trial backflip adaptation under a dynamics gap (three seeds). A vertical bar separates roles placed in different sequence transformers (\textsc{W}$|$\textsc{V}$|$\textsc{A}: one sequence transformer per role); \textsc{Separate} is the baseline of \cref{sec:exp-setup}, three decoupled networks following prior model-based trackers.}
\label{tab:sharing}
\begin{tabular}{lcccccc}
\toprule
& \multicolumn{4}{c}{Pretraining Succ. (\%)} & \multicolumn{2}{c}{Adaptation Error (cm)} \\
\cmidrule(lr){2-5}\cmidrule(lr){6-7}
Architecture & 1k & 3k & 10k & 30k & First 10 $\to$ Final 10 & $\Delta$ \\
\midrule
\textsc{WAV} (\textsc{URA})   & \textbf{77.5} & 88.4 & 93.7 & \textbf{97.0} & 10.83 $\to$ \textbf{7.33} & \textbf{$-$32\%} \\
\textsc{WA}$|$\textsc{V}      & 76.4 & 87.1 & 93.1 & 95.9 & 10.74 $\to$ 8.89          & $-$17\% \\
\textsc{WV}$|$\textsc{A}      & 66.1 & 86.4 & 92.5 & 96.1 & 10.91 $\to$ 8.31          & $-$24\% \\
\textsc{W}$|$\textsc{VA}      & 68.9 & 88.9 & 92.5 & 95.8 & 11.85 $\to$ 9.19          & $-$22\% \\
\textsc{W}$|$\textsc{V}$|$\textsc{A} & 72.4 & \textbf{91.3} & \textbf{94.7} & 96.8 & 10.93 $\to$ 7.63   & $-$30\% \\
\textsc{Separate}             & 50.6 & 79.6 & 90.7 & 94.7 & --                        & -- \\
\bottomrule
\end{tabular}
\end{table}

\paragraph{Unifying World, Value, and Action (\textsc{WAV}) beats separate networks.}
\Cref{tab:e1,fig:bodies} compare \textsc{URA} (\textsc{WAV}) with \textsc{Separate} under identical robots, data, randomization, and compute. \textsc{URA} achieves higher success and lower tracking error on all four suites. The gain is largest on LAFAN1, the most dynamic suite, where success rises from 66.4\% to \textbf{74.3\%} (+7.9 percentage points) and \textsc{URA} wins on \textbf{56 of the 61 robots} (including 80.4\% \vs 70.6\% on Galbot~ET1). This advantage holds regardless of the training corpus: trained on LAFAN1 alone, \textsc{URA} again beats \textsc{Separate} across the 61 robots on all four suites (79.5\% \vs 75.6\% on LAFAN1, 91.3\% \vs 89.9\% on AMASS; \cref{tab:lafan-only}).

To isolate why we choose the fully unified \textsc{WAV} architecture, \cref{tab:sharing} trains on G1 alone and varies which of the three roles (World, Value, Action) share the sequence transformer. Sharing all three roles (\textsc{WAV}) learns dramatically faster early in pretraining, reaching \textbf{77.5\%} success at 1k updates compared with \textbf{50.6\%} for \textsc{Separate} (+26.9 points), finishes highest at 30k updates (\textbf{97.0\%}, and 92.0\% \vs 86.7\% on in-distribution LAFAN1), and achieves the largest tracking-error reduction (\textbf{$-$32\%}, from 10.8 to 7.3\,cm) during 50-trial online backflip adaptation (\cref{tab:sharing}). Whenever the world model and actor are split into separate networks (\textsc{WV}$|$\textsc{A}, \textsc{W}$|$\textsc{VA}, \textsc{W}$|$\textsc{V}$|$\textsc{A}, or \textsc{Separate}), 1k-step success drops by 5.1 to 26.9 points. Sharing the sequence representation allows the physical features extracted by the world model to directly guide policy learning and lets the value read the same dynamics-aware history encoding.

\paragraph{Agile motions across 13 robots with one frozen policy.}
The same frozen weights also execute agile ground-contact skills across diverse embodiments. Without any robot-specific tuning, one frozen \textsc{URA} checkpoint performs verified cartwheels or forearm-supported turnovers on 13 robot models spanning 21 to 31 DoF, from the HighTorque Mini Pi Plus to the Unitree H2 Plus, with mean body errors of 5.8 to 22.3\,cm (\cref{app:agile}).

\subsection{Zero-shot control and physical grounding of the descriptor}
\label{sec:exp-zs}

For multi-robot pretraining to build a generalizable physical prior rather than memorizing 61 discrete robot IDs, the model must map the continuous 722-dimensional physical descriptor $\kappa_r$ to the corresponding dynamics and control response. We test this by evaluating \textsc{URA} zero-shot on unseen bodies and by intervening directly on the descriptor (\cref{tab:zs}).

\begin{table}[!htp]
\centering
\footnotesize
\setlength{\tabcolsep}{2.9pt}
\caption{\textbf{Zero-shot transfer and physical descriptor interventions} (success, \%). Top: unseen generated bodies (\textsc{URA}) and commercial bodies excluded from the pretraining of \textsc{URA}-HO. Middle: replacing or zeroing the descriptor $\kappa_r$ across eight probe robots. Bottom: halved joint stiffness ($K_p\times0.5$) with nominal vs.\ updated descriptor.}
\label{tab:zs}
\begin{tabular}{llcccc}
\toprule
Setting & Model & In-House & LAFAN1 & AMASS & 100STY. \\
\midrule
\multicolumn{6}{l}{\textit{Unseen bodies, no adaptation}} \\
60 generated        & \textsc{URA} & 83.7 & 64.2 & 76.6 & 66.4 \\
37 commercial & \textsc{URA}-HO & 58.6 & 20.9 & 41.3 & 32.9 \\
\midrule
\multicolumn{6}{l}{\textit{Descriptor replaced}} \\
own                 & \textsc{URA} & \textbf{96.5} & \textbf{59.7} & \textbf{95.2} & \textbf{97.0} \\
another robot's     & \textsc{URA} & 30.2 & 6.4 & 23.9 & 16.9 \\
zeroed              & \textsc{URA} & 0.8 & 0.0 & 0.0 & 0.0 \\
\midrule
\multicolumn{6}{l}{\textit{Stiffness halved ($K_p\times 0.5$)}} \\
nominal desc.       & \textsc{Separate} & 54.5 & 8.8 & 42.2 & 27.3 \\
                    & \textsc{URA}      & 57.5 & 8.8 & 40.0 & 31.5 \\
updated desc.       & \textsc{Separate} & 24.0 & 1.0 & 9.5 & 5.8 \\
                    & \textsc{URA}      & \textbf{77.0} & \textbf{29.5} & \textbf{73.8} & \textbf{69.5} \\
\bottomrule
\end{tabular}

\end{table}

\paragraph{Zero-shot transfer to 97 unseen generated and commercial bodies.}
We first construct 60 unseen bodies by perturbing the joint axes, link masses and inertias, degrees of freedom, and actuator ratios of the training designs. Given only their descriptors, \textsc{URA} tracks \textbf{83.7\%} of In-House motions and \textbf{64.2\%} of LAFAN1 motions zero-shot (\cref{tab:zs}, top), with lower tracking error than \textsc{Separate} (8.5 \vs 9.3\,cm In-House G-MPKPE). To test transfer to entirely new hardware designs on a clean split, we pretrain a dedicated held-out model, \textsc{URA}-HO: the same architecture and training procedure, pretrained on 72 bodies (24 commercial and 48 generated, LAFAN1 motions only) that exclude the 37 commercial humanoids it is tested on; \textsc{Separate} is trained on the same split. Without any adaptation, \textsc{URA}-HO succeeds on \textbf{58.6\%} of In-House and \textbf{41.3\%} of AMASS motions across these 37 unseen robots. On the unseen 22-DoF, 0.9\,m Primebot~Q1, for example, \textsc{URA}-HO tracks \textbf{81.5\%} of In-House, \textbf{65.0\%} of AMASS, and \textbf{39.0\%} of LAFAN1 motions zero-shot, outperforming \textsc{Separate} by 16.7 to 26.8 percentage points (64.2\%, 48.3\%, and 12.2\%).

\paragraph{Control is governed by the descriptor, not memorized identity.}
Holding the physical robot, reference motion, and weights fixed while replacing a robot's descriptor with another robot's drops In-House success from \textbf{96.5\%} to 30.2\%, and zeroing the descriptor drops it to 0.8\% (\cref{tab:zs}, middle; 98\% to 21.8\% and 0\% on ET1). Swapping in a morphologically similar body (\eg, H2 for G1) degrades performance far less than a dissimilar one (ELF3), and output joint targets shift in proportion to the morphological distance (\cref{app:conditioning}).

\paragraph{Why \textsc{WAV} grounds the descriptor in physics.}
Crucially, when joint stiffness is halved in simulation ($K_p\times0.5$, \cref{tab:zs}, bottom), updating the descriptor to report the reduced stiffness lets \textsc{URA} (\textsc{WAV}) automatically compensate: success jumps from 57.5\% to \textbf{77.0\%} on In-House, from 40.0\% to \textbf{73.8\%} on AMASS, and from 31.5\% to \textbf{69.5\%} on 100STYLE. In contrast, when \textsc{Separate} is given the exact same updated descriptor, its performance collapses from 42.2\% to \textbf{9.5\%} on AMASS. Under moderate stiffness shifts ($K_p\times0.7$ and $K_p\times1.5$), reporting the new stiffness keeps \textsc{URA} at its nominal baseline across all four suites (94.5--97.5\% on AMASS and 100STYLE), whereas \textsc{Separate} loses 5 to 20 points (\cref{tab:kp-full}); on ET1 at $K_p\times2.0$, \textsc{URA} maintains 94--98\% (76\% on LAFAN1) versus 50--84\% for \textsc{Separate}. Because \textsc{WAV} trains the shared descriptor representation under both world-model dynamics prediction and policy optimization, the model understands how a physical parameter change alters dynamics and adjusts its actions accordingly, providing the physical foundation for the fast adaptation demonstrated in \cref{sec:exp-practice,sec:exp-engine}.

%% file: sec/appendix/a_conditioning.tex
\subsection{Paired Morphology-Conditioning Interventions}
\label{app:conditioning}
We hold the physical robot, reference motion, proportional and derivative gains ($K_p$ and $K_d$), action scale, and initial state fixed, and replace only the 722-dimensional morphology-conditioning vector. G1, H2, and ELF3 share 29 active joint slots, allowing condition replacement without changing the action dimension. We evaluate a frozen \textsc{URA} checkpoint (30k updates) on G1 and H2, using 75 LAFAN clips per condition, including 25 walking and 12 running clips.

\Cref{tab:cond-intervention} reports completion under correct, similar-morphology, and ELF3 conditioning. \Cref{tab:cond-intervention-detail} additionally reports clip-level outcome changes and joint-target RMS differences over 225 fixed states. The success-to-failure count covers the full set of 75 clips, rather than only walking and running. The reverse failure-to-success count is zero in every intervention. The eight-robot probe in \cref{sec:exp-zs} additionally evaluates a zeroed descriptor.

\begin{table}[!tp]
\centering
\footnotesize
\setlength{\tabcolsep}{4pt}
\caption{\textbf{Paired morphology-conditioning interventions.} Completed LAFAN1 clips (/75) when replacing only the input physical descriptor $\kappa_r$.}
\label{tab:cond-intervention}
\begin{tabular}{llccc}
\toprule
Policy & Robot & Correct & Similar morph. & ELF3 \\
\midrule
\textsc{URA} & G1 & 48/75 & 37/75 (H2) & 0/75 \\
\textsc{URA} & H2 & 53/75 & 25/75 (G1) & 0/75 \\
\bottomrule
\end{tabular}
\end{table}

\begin{table}[!tp]
\centering
\footnotesize
\setlength{\tabcolsep}{2.5pt}
\caption{\textbf{Clip-level outcomes and joint-target shifts under descriptor interventions.} Completed walking/running clips, success-to-failure flips (S$\to$F, /75), and joint-target RMS shifts relative to the true descriptor.}
\label{tab:cond-intervention-detail}
\begin{tabular}{llccccc}
\toprule
Robot & Input & Walk & Run & S$\to$F & RMS (rad) & ($^\circ$) \\
\midrule
G1 & G1 (correct)  & 23/25 & 10/12 & --  & --     & --      \\
G1 & H2         & 22/25 &  4/12 & 11 & 0.1029 & 5.89  \\
G1 & ELF3       &  0/25 &  0/12 & 48 & 0.2357 & 13.50 \\
\midrule
H2 & H2 (correct)  & 23/25 &  9/12 & --  & --     & --      \\
H2 & G1         & 18/25 &  0/12 & 28 & 0.1055 & 6.04  \\
H2 & ELF3       &  0/25 &  0/12 & 53 & 0.2389 & 13.69 \\
\bottomrule
\end{tabular}
\end{table}

%% file: sec/appendix/b_payload.tex
\subsection{Zero-Shot Payload Transfer}
\label{app:payload}
The nominal G1 morphology is included in training; this experiment tests transfer to modified dynamics within the same robot model. We evaluate a +3.45\,kg backpack and a +7\,kg variant; inertias are completed using uniform-density CAD estimates, and all policies use the same model file. The descriptor is left at its nominal value, so the payload is unknown to the controller.

We use the 75 held-out LAFAN1 segments of subject~4 with frozen weights and no fine-tuning. \Cref{tab:payload-zeroshot} reports total, walking, and running completions.

\begin{table}[!tp]
\centering
\footnotesize
\setlength{\tabcolsep}{4pt}
\caption{\textbf{Zero-shot payload transfer on Unitree G1.} Completed held-out LAFAN1 clips with an unmodeled backpack payload.}
\label{tab:payload-zeroshot}
\begin{tabular}{llccc}
\toprule
Payload & Policy & Total / 75 & Walk / 25 & Run / 12 \\
\midrule
\multirow{3}{*}{+3.45\,kg}
 & SuperMimic~\cite{liao2026supermimic} & 16 & 9 & 3 \\
 & Official ScaleBFM & 42 & 25 & 4 \\
 & \textsc{URA}        & \textbf{45} & 23 & \textbf{7} \\
\midrule
\multirow{3}{*}{+7\,kg}
 & SuperMimic~\cite{liao2026supermimic} & 9 & 7 & 2 \\
 & Official ScaleBFM & 41 & \textbf{24} & 3 \\
 & \textsc{URA}        & \textbf{42} & 23 & \textbf{6} \\
\bottomrule
\end{tabular}
\end{table}

%% file: sec/appendix/j_agile_motions.tex
\label{app:agile_motions}
We evaluate the frozen \textsc{URA} policy exported to ONNX. Its 31 output slots are mapped to each robot's active joints. Control runs at 50\,Hz, with each robot's own $K_p/K_d$, torque limits, armature, ground-contact settings, and self-collision settings. Reference forcing is disabled; there is no fine-tuning and failed clips are not reset.

A verified example must satisfy all checks: the maximum, across frames, of mean body-position error in world coordinates is at most 0.5\,m; at least three frames show clear inversion; the realized rotation agrees with the reference; and during the final 0.5\,s the pelvis is upright and meets the height criterion, angular speed is below 2.5\,rad/s, and ground contact is maintained.

\Cref{tab:cartwheel} lists verified cartwheels and forearm-supported turnovers on 13 robot models, all performed by the same frozen policy without any robot-specific training. Aerial flips, which the frozen policy does not perform zero-shot, are acquired through adaptation (\cref{sec:exp-practice}).

\begin{table}[!htp]
\centering
\footnotesize
\setlength{\tabcolsep}{4pt}
\caption{\textbf{Zero-shot cartwheels and turnovers across 13 humanoids} using a single frozen \textsc{URA} policy.}
\label{tab:cartwheel}
\begin{tabular}{lccc}
\toprule
Robot & DoF & Motion & Error (cm) \\
\midrule
HighTorque Mini Pi Plus & 22 & Cartwheel & \textbf{5.8} \\
Booster K1              & 22 & Cartwheel & 5.9 \\
HighTorque Hi           & 21 & Cartwheel & 7.3 \\
MagicBot Z1             & 23 & Cartwheel & 8.3 \\
LimX Luna               & 27 & Cartwheel & 9.9 \\
XBot L7                 & 29 & Cartwheel & 10.5 \\
Unitree R1              & 26 & Cartwheel & 11.3 \\
RoboParty RP1           & 24 & Cartwheel & 12.6 \\
LimX Oli EDU            & 31 & Cartwheel & 12.7 \\
Booster T2              & 31 & Cartwheel & 14.5 \\
EngineAI PM01           & 24 & Turnover & 16.2 \\
Unitree H2              & 29 & Cartwheel & 19.0 \\
Unitree H2 Plus         & 31 & Cartwheel & 22.3 \\
\bottomrule
\end{tabular}
\end{table}

%% file: sec/appendix/n_ndm.tex
\section{Comparison with HumanoidNDM}
\label{app:ndm}

HumanoidNDM~\cite{chen2026humanoidndm} (NDM in the tables) is the closest prior work: it fits a proprioceptive dynamics network on target-robot trajectories and improves a tracker by backpropagating an analytic tracking loss through 64--128-step imagined rollouts, without a value function. We compare the two methods in both directions, each time changing only the model-based learning component: HumanoidNDM's dynamics model and objective inside \textsc{URA}'s protocol on generalist trackers (\cref{tab:ndm-ht}), and \textsc{URA} inside HumanoidNDM's single-motion benchmark (\cref{tab:ndm-mbpf}). We then compare world-model prediction and policy-gradient quality on identical target data (\cref{tab:ndm-wm,tab:ndm-grad}).

\paragraph{HumanoidNDM in \textsc{URA}'s protocol.}
We replace \textsc{URA}'s world--value model with HumanoidNDM's dynamics network and analytic loss (joint angle, pelvis roll/pitch, joint-angle smoothness as a second difference, and forward-kinematics body position and orientation, with the weights 10/10/100/1/1 of the authors' G1 swing-arm deployment configuration), imagining 32--64 steps instead of the authors' 64--128 to stay close to \textsc{URA}'s 32-step horizon. We do not port HumanoidNDM's structured reference perturbations, which act on single-motion joint-angle references, whereas ScaleBFM and SONIC track keypoint references. Unless noted otherwise, the protocol follows \cref{tab:universal-bench}: worn joints, the same 200 adaptation motions and nominal-simulation replicas, the same ScaleBFM and SONIC actors, and the same HumanTracker evaluation. To match the pretrained initialization of \textsc{URA}'s world model, HumanoidNDM's dynamics network is first pretrained for 30k steps on nominal G1 simulation data; it is then calibrated on target rollouts before every policy update. For each tracker we report the best of three actor learning rates ($8\times10^{-7}$, $8\times10^{-6}$, $8\times10^{-5}$) after 400 trials. We also run HumanoidNDM's native schedule on ScaleBFM: one update after every trial, a dynamics network trained from scratch on target data only without simulation replicas, and one of the authors' G1 actor learning rates ($2\times10^{-5}$), for 200 trials with three seeds.

HumanoidNDM does not improve either generalist tracker (\cref{tab:ndm-ht}). ScaleBFM stays at its zero-shot level (70.7\% $\to$ 69.6\%), and the native schedule lowers it to 63.0\%. SONIC degrades at every learning rate (best: 72.5\% $\to$ 42.5\%). In all three cases, G-MPJPE also rises above that of the zero-shot tracker (ScaleBFM: 86.1 $\to$ 89.7\,cm, and 128.7\,cm with the native schedule; SONIC: 119.1 $\to$ 194.2\,cm), consistent with the increased global drift in HumanoidNDM's own benchmark (\cref{tab:ndm-mbpf}). For SONIC with the middle learning rate, the imagined and simulated losses move apart: from trial 0 to trial 80, the imagined roll/pitch loss drops from 0.80 to 0.53, whereas the roll/pitch loss on simulator rollouts doubles (1.04 $\to$ 2.07). This is consistent with the policy exploiting errors of the dynamics model over long imagined rollouts without a value function.

\begin{table}[t]
\centering
\footnotesize
\setlength{\tabcolsep}{2pt}
\caption{\textbf{HumanoidNDM \vs \textsc{URA} on generalist trackers} (HumanTracker G1, worn joints, the evaluation of \cref{tab:universal-bench}; MPJPE and G-MPJPE in cm, joint MAE in rad). Zero-shot and \textsc{URA} rows are from \cref{tab:universal-bench}. NDM: HumanoidNDM's dynamics network and loss, best of three actor learning rates; native: HumanoidNDM's native schedule, mean of three seeds.}
\label{tab:ndm-ht}
\begin{tabular*}{\columnwidth}{@{\extracolsep{\fill}}ll cccc@{}}
\toprule
Policy & Adaptation & Succ.\,$\uparrow$ & MPJPE\,$\downarrow$ & G-MPJPE\,$\downarrow$ & J.\ MAE\,$\downarrow$ \\
\midrule
\multirow{4}{*}{ScaleBFM}
 & zero-shot              & 70.7 & 3.50 & 86.1 & 0.123 \\
 & NDM                    & 69.6 & 3.60 & 89.7 & 0.123 \\
 & NDM, native            & 63.0 & 5.21 & 128.7 & 0.144 \\
 & \textsc{URA}           & \textbf{83.6} & \textbf{2.25} & \textbf{56.9} & \textbf{0.100} \\
\midrule
\multirow{3}{*}{SONIC}
 & zero-shot              & 72.5 & 7.30 & 119.1 & 0.174 \\
 & NDM                    & 42.5 & 17.80 & 194.2 & 0.264 \\
 & \textsc{URA}           & \textbf{86.8} & \textbf{2.97} & \textbf{78.7} & \textbf{0.113} \\
\bottomrule
\end{tabular*}
\end{table}

\paragraph{\textsc{URA} in HumanoidNDM's benchmark.}
We run \textsc{URA} in the authors' implementation of HumanoidNDM's G1 simulation benchmark: 15 single-motion tasks (five motions, each under three of: low friction, softer or stiffer joint gains, added link mass), 201 rounds with one target trajectory per round, three seeds. Data collection, initial policies, and evaluation are unchanged; only the model-based update is replaced by \textsc{URA}'s: \textsc{WAV} initialized from the pretrained prior and calibrated on target data only, without nominal-simulation replicas, together with \textsc{URA}'s critic and actor objective, updated every ten rounds. Because the initial policies already track these motions closely (2.23\,cm MPJPE) and every round revisits the same short motion, the default position reward is nearly saturated (97\% of its maximum on a representative task). We therefore halve the position and orientation kernel widths ($\sigma{=}0.15$\,m and $0.2$\,rad) and scale the learning rates of the world model, critic, and actor to 0.001 of their pretraining values ($1.6\times10^{-6}$, $1.6\times10^{-6}$, and $8\times10^{-7}$). These settings, and the loss strength of the ablation below, were screened on 5 of the 15 tasks with two seeds, confirmed on all 15, and are shared by all tasks, whereas the benchmark sets HumanoidNDM's actor learning rate per motion ($2\times10^{-5}$, $10^{-4}$, or $5\times10^{-4}$). We evaluate the final policies with our metrics on the same rollouts used by the benchmark's own evaluation, and also report the benchmark's native errors (joint angle, local body position and orientation, pelvis roll/pitch) as the relative change from the initial policy. We average the native errors over rollouts without a fall, and over the 13 tasks in which the initial policy never falls so that every task has a complete reference value.

\textsc{URA} reaches a higher success rate and a lower MPJPE and G-MPJPE than HumanoidNDM (\cref{tab:ndm-mbpf}). HumanoidNDM attains a lower joint MAE and larger reductions of its own errors, which its loss optimizes directly, but its global error increases above the initial policy (14.3 $\to$ 18.9\,cm), because its loss is defined in a yaw-free local frame and does not penalize root drift or heading. When we add HumanoidNDM's loss to \textsc{URA}'s actor objective (last row; the benchmark's task weights 10/10/10/1/1, loss weight fixed at the first update so that its gradient norm is three times that of \textsc{URA}'s objective, and learning rates at 0.003 of their pretraining values), \textsc{URA}'s engine surpasses HumanoidNDM on every metric of both kinds, with less than half of its global error. At the same learning rates without the added loss, \textsc{URA} reaches 96.3\% success, 1.70\,cm MPJPE, 9.8\,cm G-MPJPE, and 0.054\,rad joint MAE, and changes the native errors by $-$0.1\%, $-$10.3\%, $-$20.3\%, and $+$26.0\%; the further reduction of the native errors therefore comes from the added loss, not from the larger learning rates. On the 10 tasks outside the five-task screening subset, \textsc{URA} and the ablation still exceed HumanoidNDM in success (97.8\% for both \vs 92.2\%), MPJPE (1.38 and 0.95 \vs 1.58\,cm), and G-MPJPE (9.5 and 9.0 \vs 21.1\,cm), and the ablation also in joint MAE (0.039 \vs 0.046\,rad) and all four native errors (on the 8 of these tasks in which the initial policy never falls).

\begin{table*}[t]
\centering
\footnotesize
\setlength{\tabcolsep}{3pt}
\caption{\textbf{\textsc{URA} in HumanoidNDM's G1 benchmark} (15 single-motion tasks, 201 rounds, three seeds). Left: our metrics, all clips pooled; success weights clips equally and the three errors are frame-weighted. Right: the benchmark's native errors, relative change from the initial policy over rollouts without a fall, averaged over the 13 tasks in which the initial policy never falls (negative is better). Last row: an ablation that adds HumanoidNDM's loss to \textsc{URA}'s actor objective.}
\label{tab:ndm-mbpf}
\begin{tabular*}{\textwidth}{@{\extracolsep{\fill}}l cccc cccc@{}}
\toprule
 & \multicolumn{4}{c}{Our metrics} & \multicolumn{4}{c}{Benchmark errors, change from initial policy} \\
\cmidrule(lr){2-5}\cmidrule(l){6-9}
 & Succ. (\%)\,$\uparrow$ & MPJPE (cm)\,$\downarrow$ & G-MPJPE (cm)\,$\downarrow$ & J.\ MAE (rad)\,$\downarrow$ & Joint angle & Body pos. & Body rot. & Roll/pitch \\
\midrule
Initial policy                     & 93.3 & 2.23 & 14.3 & 0.056 & -- & -- & -- & -- \\
HumanoidNDM~\cite{chen2026humanoidndm} & 94.8 & 1.41 & 18.9 & 0.048 & $-$15.6\% & $-$20.7\% & $-$25.8\% & $-$8.3\% \\
\textsc{URA}                       & \textbf{98.5} & 1.34 & \textbf{8.6} & 0.053 & $-$2.5\% & $-$10.4\% & $-$19.3\% & $+$4.4\% \\
\midrule
\textsc{URA} + HumanoidNDM loss    & \textbf{98.5} & \textbf{0.91} & 9.1 & \textbf{0.039} & \textbf{$-$28.1\%} & \textbf{$-$34.5\%} & \textbf{$-$56.2\%} & \textbf{$-$22.9\%} \\
\bottomrule
\end{tabular*}
\end{table*}

\paragraph{World-model prediction on identical target data.}
We collect worn-joint rollouts of the frozen ScaleBFM on the 200 adaptation motions of \cref{tab:universal-bench} and compare open-loop prediction on 1{,}799 held-out HumanTracker motions never used for training or checkpoint selection (\cref{tab:ndm-wm}). HumanoidNDM's network is trained from scratch offline on these data with the authors' model and training step, and \textsc{WAV} is calibrated offline with \textsc{URA}'s world-model update; both keep the checkpoint with the lowest error on 200 separate validation motions. Errors are normalized squared errors over the state components both models predict (joint angles, finite-difference joint velocities, pelvis roll/pitch, and pelvis height); this differs from the NSE of \cref{tab:engine-compare,tab:scratch-wm}, which covers \textsc{WAV}'s full state. Within \textsc{URA}'s 32-step imagination horizon, the calibrated \textsc{WAV} is more accurate than HumanoidNDM (0.228 \vs 0.372 at $k{=}32$), and the gap is largest with little data: with a single training motion, \textsc{WAV}'s 32-step error is 10$\times$ lower (0.422 \vs 4.16). Beyond \textsc{URA}'s 32-step imagination horizon, \textsc{WAV}'s open-loop error grows faster than HumanoidNDM's ($k{=}64, 128$); \textsc{URA} therefore truncates imagination at 32 steps and bootstraps the remaining return with its value function.

\begin{table}[t]
\centering
\footnotesize
\setlength{\tabcolsep}{3pt}
\caption{\textbf{World-model prediction} on 1{,}799 held-out HumanTracker motions with worn joints: $k$-step open-loop normalized squared error ($\downarrow$). (a)~Trained or calibrated on 200 motions. (b)~$k{=}32$ \vs the number of training motions.}
\label{tab:ndm-wm}
\begin{tabular*}{\columnwidth}{@{\extracolsep{\fill}}l ccccc@{}}
\toprule
\multicolumn{6}{@{}l}{\textit{(a) Prediction horizon $k$}} \\
 & 1 & 8 & 32 & 64 & 128 \\
\midrule
HumanoidNDM (from scratch) & 0.022 & 0.127 & 0.372 & \textbf{0.556} & \textbf{0.87} \\
\textsc{WAV}, zero-shot     & 0.023 & 0.164 & 0.523 & 2.25 & 13.9 \\
\textsc{WAV}, calibrated    & \textbf{0.010} & \textbf{0.058} & \textbf{0.228} & 0.693 & 11.2 \\
\midrule
\multicolumn{6}{@{}l}{\textit{(b) Training motions, $k{=}32$}} \\
 & 1 & 10 & 50 & 200 & \\
\midrule
HumanoidNDM (from scratch) & 4.16 & 0.693 & 0.509 & 0.372 & \\
\textsc{WAV}, calibrated    & \textbf{0.422} & \textbf{0.283} & \textbf{0.293} & \textbf{0.228} & \\
\bottomrule
\end{tabular*}
\end{table}

\paragraph{Policy-gradient quality.}
On the same data, we compute the actor gradient of each objective for the frozen ScaleBFM actor on 4{,}096 fixed start states, split into 16 disjoint minibatches of 256 (\cref{tab:ndm-grad}). We report the bias-corrected signal-to-noise ratio $(\|\bar g\|^2-\operatorname{tr}\Sigma/K)/\operatorname{tr}\Sigma$, where $\bar g$ and $\Sigma$ are the mean and covariance of the $K{=}16$ minibatch gradients; its numerator is zero in expectation for a pure-noise gradient, so the ratio can be slightly negative. To check that the gradient direction is useful, we take one Adam-like sign step of size $4\times10^{-4}$ along the full-batch gradient and replay the 200 adaptation motions in simulation. With the same calibrated \textsc{WAV}, HumanoidNDM's loss over its native 64--128-step horizon has a signal-to-noise ratio of about zero and the step increases the tracking error, partly because \textsc{WAV}'s predictions drift beyond 32 steps (\cref{tab:ndm-wm}). With HumanoidNDM's own dynamics network (pretrained on nominal G1 data and calibrated with 600 gradient steps on the same target data), the signal-to-noise ratio is also about zero. Shortening the horizon to 32 steps recovers most of the signal, and \textsc{URA}'s full objective (its own reward over 32 steps with the value bootstrap) gives the highest signal-to-noise ratio and, at this step size, the largest improvement; with a four times smaller step, the 32-step HumanoidNDM loss and \textsc{URA}'s objective reduce the tracking error by similar amounts.

\begin{table}[t]
\centering
\footnotesize
\setlength{\tabcolsep}{1.5pt}
\caption{\textbf{Policy-gradient quality} for the frozen ScaleBFM actor with worn joints. Objective (imagination horizon in steps; NDM: HumanoidNDM's loss with the weights of \cref{tab:ndm-ht}) and the world model (WM) it is computed in; Random: a random direction. Bias-corrected SNR and cosine to the leave-one-out mean over 16 minibatches of 256 start states, with jackknife s.e. $\Delta$: change in local body-position error (mm) and joint MAE ($10^{-3}$\,rad) on the 200 adaptation motions after one sign step along the gradient ($\downarrow$), with the s.e. of the paired per-motion differences.}
\label{tab:ndm-grad}
\begin{tabular*}{\columnwidth}{@{\extracolsep{\fill}}ll cccc@{}}
\toprule
Objective & WM & SNR\,$\uparrow$ & Cos.\,$\uparrow$ & $\Delta$ body & $\Delta$ joint \\
\midrule
\textsc{URA} (32 + value) & \textsc{WAV} & \textbf{0.99}{\scriptsize$\pm$0.44} & \textbf{0.75}{\scriptsize$\pm$0.04} & \textbf{$-$2.3}{\scriptsize$\pm$0.6} & \textbf{$-$3.7}{\scriptsize$\pm$0.8} \\
NDM (32)      & \textsc{WAV} & 0.64{\scriptsize$\pm$0.22} & 0.64{\scriptsize$\pm$0.09} & $-$1.1{\scriptsize$\pm$0.7} & $-$2.1{\scriptsize$\pm$1.0} \\
NDM (64--128) & \textsc{WAV} & 0.00{\scriptsize$\pm$0.30} & $-$0.01{\scriptsize$\pm$0.48} & $+$2.0{\scriptsize$\pm$0.8} & $+$2.4{\scriptsize$\pm$0.6} \\
NDM (64--128) & NDM          & $-$0.01{\scriptsize$\pm$0.02} & 0.03{\scriptsize$\pm$0.09} & $+$0.1{\scriptsize$\pm$1.0} & $-$0.8{\scriptsize$\pm$0.9} \\
Random        & --           & -- & -- & $+$0.8{\scriptsize$\pm$1.0} & $+$1.0{\scriptsize$\pm$1.1} \\
\bottomrule
\end{tabular*}
\end{table}

%% file: sec/appendix/k_extra.tex
\section{Morphology Conditioning, World-Model Pretraining, and Real-World Gallery}
\label{app:extra}

\subsection{Morphology conditioning}
\begin{figure*}[t]
\centering
\includegraphics[width=\textwidth]{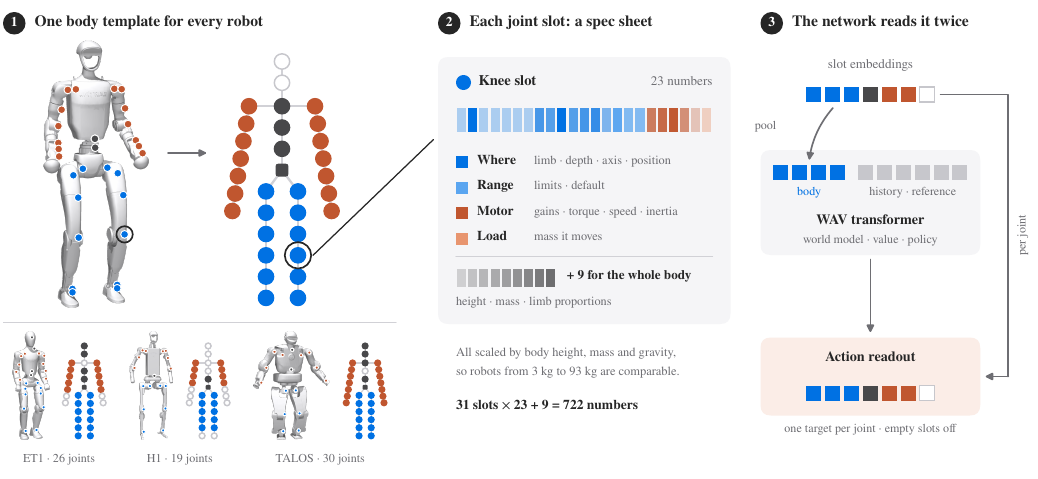}
\caption{\textbf{Morphology conditioning.} (1)~The actuated joints of every robot are assigned to the same 31 canonical slots (blue: legs; orange: arms; dark grey: waist and head; hollow: slot absent on this robot). Top: Unitree~G1 (29 of 31 slots); bottom: Galbot~ET1, Unitree~H1, and PAL~TALOS (unseen in pretraining), drawn at a common height. (2)~Each slot carries 23 dimensionless features, shown for the G1 knee and shaded by value within the 61 pretraining robots, and nine global features describe the whole body, giving $\kappa_r\in\mathbb{R}^{722}$. (3)~A shared MLP embeds every slot ($e_j$); the embeddings are pooled with the global features into the four morphology tokens of the \textsc{WAV} sequence and, per joint, modulate the slot-conditioned action readout (\cref{eq:slot_head}).}
\label{fig:morph}
\end{figure*}

\Cref{fig:morph} illustrates how the body descriptor $\kappa_r$ of \cref{app:impl} is built from a robot's specification and where it enters the network.

\subsection{Pretrained vs.\ from-scratch world and value models on identical target data}
\label{app:scratch-wm}
To separate the prior from the data, as a complement to \cref{tab:engine-compare}, we refit the world and value models offline on a fixed set of target transitions and then improve the same ScaleBFM actor by BPTT in imagination (\cref{tab:scratch-wm}). The transitions are those ScaleBFM collected during its online adaptation with worn joints in \cref{tab:universal-bench} (200 adaptation episodes on HumanTracker, 40 on LAFAN1), split by episode into 80\% training and 20\% validation. Both arms use the same \textsc{WAV} architecture (\cref{sec:method:practice}): the pretrained arm starts from the multi-robot checkpoint and trains 4.23M parameters with the morphology context frozen, while the scratch arm trains all 8.86M parameters it uses, including the context, from random initialization. Each arm keeps the world-model checkpoint and learning rate with the lowest 32-step validation NSE, fits the critic with the same budget, and then runs the actor-update budget of online adaptation. A smaller scratch model (2.23M parameters, half width, weight decay) controls for capacity.
With the pretrained engine, offline adaptation nearly matches online adaptation (83.4\% \vs 83.6\% on HumanTracker, 43.1\% \vs 47.1\% on LAFAN1). From scratch, the world model reaches a lower training error but a higher validation error, \ie, it overfits the target data; the actor gains less on HumanTracker (80.6\%) and ends below its starting point on LAFAN1 (24.2\% \vs 27.5\%). Paired per-clip McNemar tests pooled over the three seeds favor pretraining on both benchmarks (342 \vs 136 clips solved by only one arm, $p<10^{-20}$; 30 \vs 1, $p<10^{-7}$). The smaller scratch model underfits instead and does no better (21.6\%). The same gap appears on real-robot data: on transitions from one hardware adaptation session of ScaleBFM on the G1 (walk1, split into 123 training and 31 test segments), the pretrained world model reaches a 32-step open-loop test loss of \textbf{2.19}, against 4.61 for the best of five learning rates from scratch.

\begin{table*}[t]
\centering
\footnotesize
\setlength{\tabcolsep}{5pt}
\caption{\textbf{Pretrained \vs from-scratch world and value models on identical target data} (worn joints, ScaleBFM actor). World and value models are refit offline on the transitions of ScaleBFM's online adaptation in \cref{tab:universal-bench}, then the actor is improved by BPTT. NSE: 32-step open-loop normalized squared error of the world model on held-out (val.) and training episodes. Offline rows: mean $\pm$ std over three seeds; the first two rows of each block are from \cref{tab:universal-bench}.}
\label{tab:scratch-wm}
\begin{tabular*}{\textwidth}{@{\extracolsep{\fill}}ll c cc ccc@{}}
\toprule
Benchmark & World \& value model & Trained params & NSE val.\,$\downarrow$ & NSE train & Success (\%)\,$\uparrow$ & MPJPE (cm)\,$\downarrow$ & G-MPJPE (cm)\,$\downarrow$ \\
\midrule
\multirow{4}{*}{HumanTracker}
 & before adaptation                 & --    & --                         & --                & 70.7                        & 3.50                        & 86.1 \\
 & online, pretrained               & 4.23M & --                         & --                & 83.6                        & 2.25                        & 56.9 \\
\cmidrule(l){2-8}
 & offline, from scratch             & 8.86M & 0.106 $\pm$ 0.012          & 0.025 $\pm$ 0.012 & 80.6 $\pm$ 1.1              & 2.64 $\pm$ 0.10             & 74.5 $\pm$ 7.2 \\
 & offline, pretrained (\textsc{URA}) & 4.23M & \textbf{0.081} $\pm$ 0.009 & 0.032 $\pm$ 0.009 & \textbf{83.4} $\pm$ 0.8     & \textbf{2.32} $\pm$ 0.03    & \textbf{59.3} $\pm$ 1.7 \\
\midrule
\multirow{5}{*}{LAFAN1}
 & before adaptation                 & --    & --                         & --                & 27.5                        & 8.91                        & 215.9 \\
 & online, pretrained               & 4.23M & --                         & --                & 47.1                        & 4.48                        & 148.8 \\
\cmidrule(l){2-8}
 & offline, from scratch (small)     & 2.23M & 0.305 $\pm$ 0.074          & 0.150 $\pm$ 0.029 & 21.6 $\pm$ 7.1              & 10.14 $\pm$ 0.40            & 247.5 $\pm$ 9.1 \\
 & offline, from scratch             & 8.86M & 0.236 $\pm$ 0.030          & 0.022 $\pm$ 0.004 & 24.2 $\pm$ 2.3              & 7.72 $\pm$ 0.07             & 209.2 $\pm$ 4.3 \\
 & offline, pretrained (\textsc{URA}) & 4.23M & \textbf{0.158} $\pm$ 0.033 & 0.047 $\pm$ 0.010 & \textbf{43.1} $\pm$ 2.0     & \textbf{4.89} $\pm$ 0.53    & \textbf{152.9} $\pm$ 8.6 \\
\bottomrule
\end{tabular*}
\end{table*}

\subsection{Qualitative real-world results}
\label{sec:supp_realworld_qualitative}
\begin{figure*}[t]
\centering
\includegraphics[width=\textwidth]{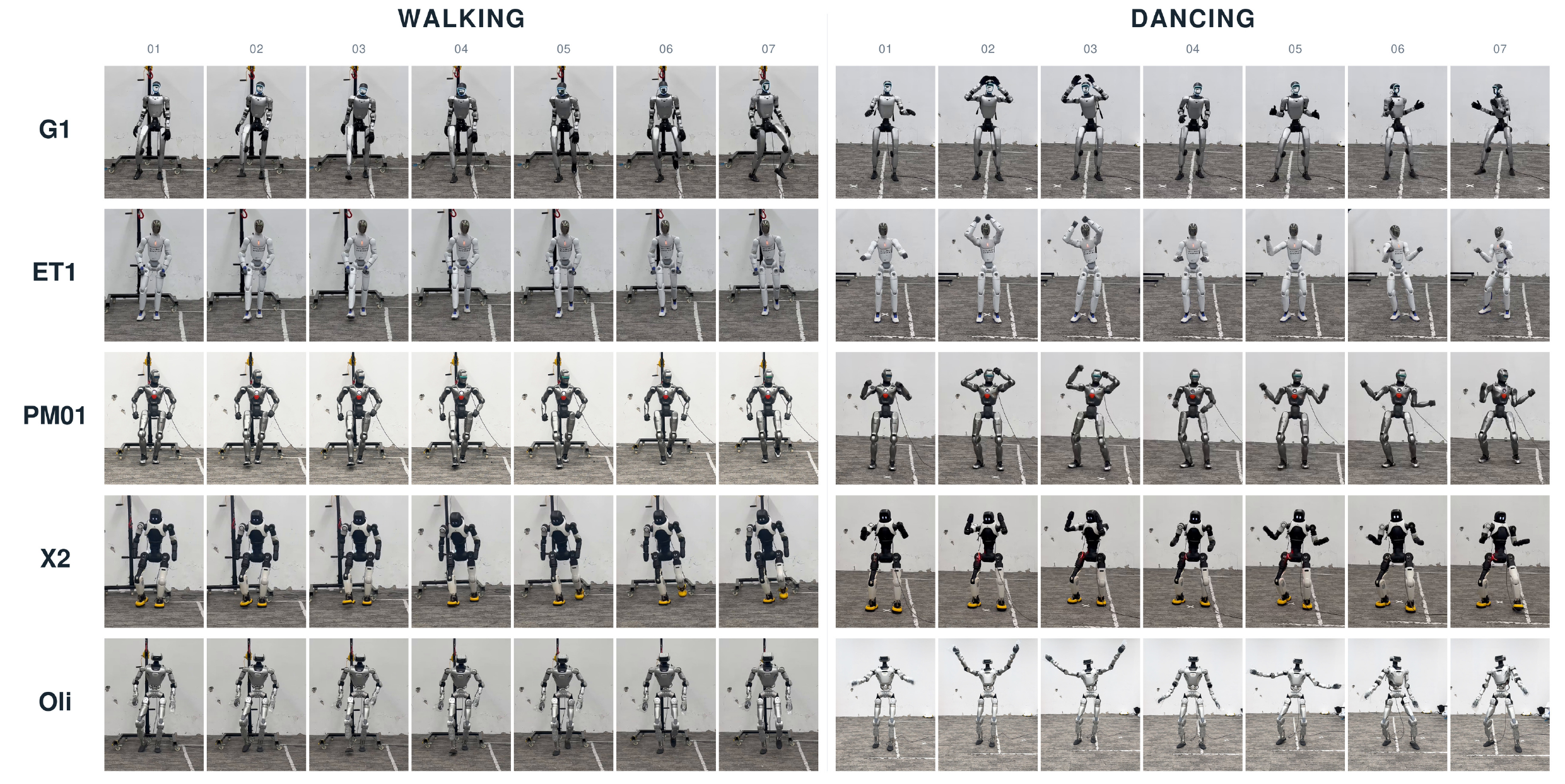}
\caption{\textbf{Real-world walking and dancing across five humanoid platforms.} From top to bottom: Unitree~G1, Galbot~ET1, EngineAI~PM01, AgiBot Lingxi~X2, and LimX~Oli. For each platform, seven selected frames are shown in chronological order for walking (left) and dancing (right). Each frame is cropped, resized, and aligned by pelvis position for visualization; column indices give the frame order within each sequence.}
\label{fig:supp_realworld_walk_dance}
\end{figure*}

\Cref{fig:supp_realworld_walk_dance} shows selected real-world walking and dancing sequences on five humanoid platforms, a qualitative overview of motion execution across embodiments.

